\documentclass{article}
\ifdefined\pdfminorversion
\fi
\usepackage[utf8]{inputenc}
\usepackage[T1]{fontenc}
\usepackage{amsmath,amssymb}
\DeclareMathSizes{7.7}{8}{8}{8}
\newcommand{\diagramfont}{\fontsize{7.7}{8.25}\selectfont}
\newcommand{\diagramcode}[1]{{\fontfamily{lmtt}\fontseries{lc}\selectfont #1}}
\usepackage{booktabs}
\usepackage{array}
\usepackage{longtable}
\usepackage{graphicx}
\usepackage{microtype}
\usepackage{xcolor}
\usepackage{tikz}
\usetikzlibrary{arrows.meta,positioning}
\usepackage{needspace}
\usepackage{xurl}
\usepackage[hyperfootnotes=false]{hyperref}

\usepackage[preprint]{icml2027}

\newcommand{\software}{SAGEflex}
\newcommand{\R}{\mathbb{R}}

\newcommand{\oxfordauthor}[1]{%
  \ifdefined\ispreprint\icmlauthor{#1}{}\else\icmlauthor{#1}{ox}\fi}

\ifdefined\ispreprint
  \renewcommand{\toptitlebar}{\hrule height1pt \vskip .2in}
  \renewcommand{\bottomtitlebar}{\vskip .2in \hrule height1pt \vskip .23in}
  \makeatletter
  \renewcommand{\printAffiliationsAndNotice}[1]{%
    \global\icml@noticeprintedtrue
    {\let\@makefntext\@firstofone
     \footnotetext{\raggedright
       Correspondence to: \icmlcorrespondingauthor@text.\par
       \medskip\Notice@String}}}
  \makeatother
\fi

\begin{document}
\twocolumn[
  \icmltitle{SAGEflex: A Platform for Scalable Agent-based Grid-Edge Flexibility}
  \begin{icmlauthorlist}
    \ifdefined\ispreprint\setlength{\baselineskip}{14pt}\fi
    \oxfordauthor{Yihong Zhou}\quad
    \oxfordauthor{Dylan Cope}\quad
    \oxfordauthor{Hongtai Zeng}\quad
    \oxfordauthor{Abhishek Dasgupta}%
    \ificmlshowauthors\par\fi
    \oxfordauthor{James Briant}\quad
    \oxfordauthor{Jakob Foerster}\quad
    \oxfordauthor{Thomas Morstyn}
  \end{icmlauthorlist}
  \ifdefined\ispreprint
    \vskip 3pt
    {\centering\itshape University of Oxford\par}
  \else
    \icmlaffiliation{ox}{University of Oxford}
  \fi
  \icmlcorrespondingauthor{Thomas Morstyn}{thomas.morstyn@eng.ox.ac.uk}
  \ificmlshowauthors
    \vskip 6pt
    {\centering\small
     \href{https://sageflex.org}{%
       % The four rockets occupy the left square of the logo.
       \raisebox{-.57em}{\includegraphics[viewport=0 0 176 176,clip,height=1.7em]{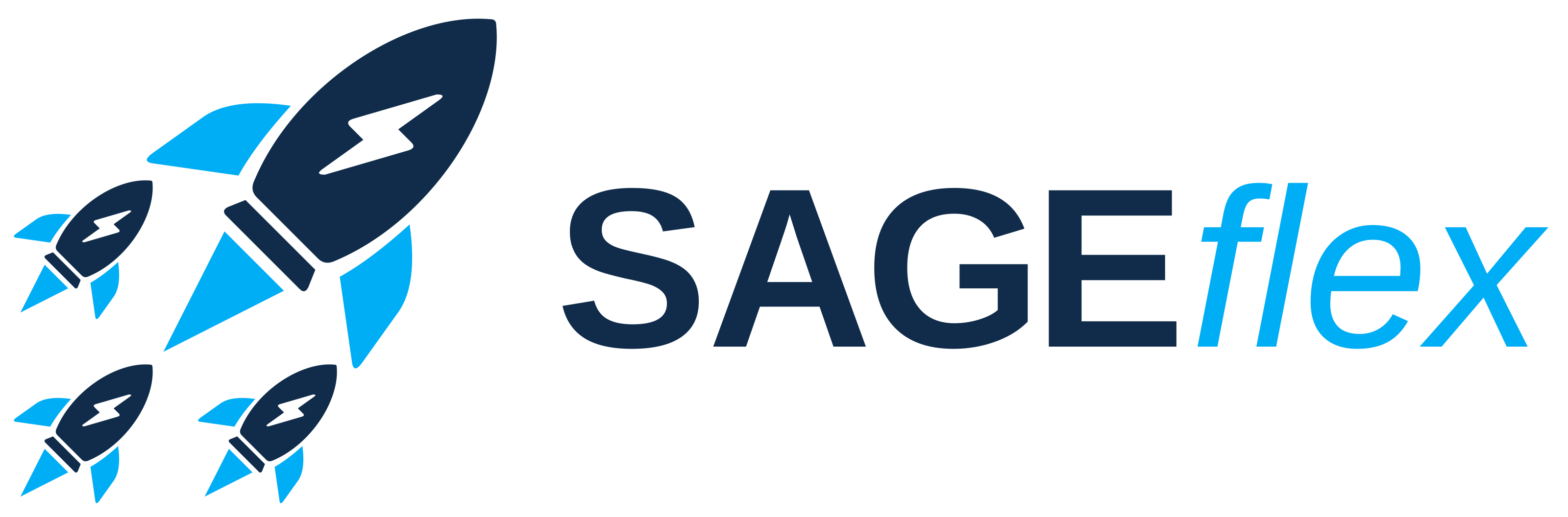}}%
       \enspace\texttt{sageflex.org}}\par}
    \vskip .2in
  \else
    \vskip .3in
  \fi
]
\printAffiliationsAndNotice{}

% Role: capabilities, completed evidence, and measured execution boundaries.
\begin{abstract}
To accommodate growing variable renewable generation and electrical demand without time-consuming and capital-intense network reinforcement, it is important to coordinate the millions of flexible grid-edge devices being added to power grids. This must be done under high uncertainty and nonlinear, nonconvex alternating current (AC) power flow constraints. Multi-agent learning allows scalable online execution, but offline training and development require repeated simulation, and existing learning platforms do not support grid-edge coordination at the million device scale.
We present \software, an accelerator-agnostic platform built on open-source JAX with four key features.
1)~Its extendable structure spans sites, distribution and transmission networks.
2)~Jointly compiling simulation and learning increases GPU throughput by up to \(14.2\times\). With 3,000 agents, \software{} achieves \(626.3\)--\(818.9\times\) the throughput of EPyMARL with 100 persistent CPU workers.
3)~On one workstation GPU, sparse AC power flow is \(116\times\) faster than Numba-accelerated pandapower on a 70,000-bus transmission network and \(142\times\) faster than OpenDSS on an 853,503-node distribution network. At batch size 100, geometric mean speedups over NVIDIA cuDSS are \(1.55\times\) and \(1.26\times\) for transmission and distribution, respectively.
4)~Sparse implicit differentiation of AC power flow, which supports more efficient learning while adding only 15.6\% and 48.9\% to the respective forward solve times on the two largest networks.
Using four GH200 GPUs, \software{} trained 1,020,000 agents without parameter sharing for 614,400 environment steps in 1.82 hours on a 1,024,206-node network (comparable in scale to the UK electricity grid down to the lowest secondary substation level).
\end{abstract}

\section{Introduction}
\label{sec:intro}

Decarbonisation and the electrification of heating and transportation are driving rapid growth in the number of \textit{grid-edge resources}, such as distributed renewables, battery storage, electric vehicles, and heat pumps. One of the benefits these devices can provide is \textit{flexibility} to power system operators. Flexibility is the grid's ability to adjust electricity supply and demand quickly and reliably to keep them balanced across changing conditions and timeframes. Grid-edge devices can provide this through controllable power consumption or injection, alleviating the need for time-consuming and capital-intensive network upgrades. Collectively, they can offer flexibility on a scale comparable to multiple large conventional power plants. Their potential global value is estimated at USD~270~billion by 2040 \citep{iea_value}.
In Great Britain, natural gas accounts for roughly three-quarters of grid constraint costs \citep{renewableuk2025constraints}. Gas-fired
generators are also estimated to have set the wholesale
electricity price half the time
\citep{williamson2026gas}. Harnessing grid-edge flexibility
has the potential to substantially reduce reliance on fossil-fuel generation
and lower consumer electricity bills by reducing both grid
constraint costs and the frequency with which gas sets the
wholesale electricity price.

However, unlocking this value poses significant algorithmic challenges: coordinating millions of grid-edge devices, accounting for nonlinear, nonconvex alternating-current power flow physics and constraints from local distribution networks to national transmission networks, and managing substantial uncertainty associated with weather and human behaviour \citep{zhou2024aggregated}.

\begin{table*}[tp]
\centering
\caption{Grid simulation and learning software. Four comparison dimensions include (1) support for an extendable MARL architecture, (2) GPU compilation of a full learner update, (3) sparse GPU AC power flow and (4) sparse GPU implicit gradients. T and D denote transmission and distribution. In this paper, each bus is represented by a single electrical node in balanced transmission networks and by one electrical node per modelled phase (up to three) in unbalanced distribution networks. Duplicated agents in parallel environments are not counted. A dash indicates an absent feature.}
\label{tab:software-features}
\footnotesize
\setlength{\tabcolsep}{2pt}
\renewcommand{\arraystretch}{1.22}
\begin{tabular}{@{}>{\raggedright\arraybackslash}p{.26\linewidth}*{2}{>{\centering\arraybackslash}p{.048\linewidth}}*{2}{>{\centering\arraybackslash}p{.082\linewidth}}>{\centering\arraybackslash}p{.21\linewidth}>{\centering\arraybackslash}p{.215\linewidth}@{}}
\toprule
Software & (1) & (2) & (3) & (4) & Demonstrated AC network & Demonstrated agents \\
\midrule
% pandapower (Numba) / OpenDSS \cite{thurner2018pandapower,opendss,donnot2026benchmark} & -- & -- & -- & -- & 70,000 buses / 853,503 nodes (ours) & -- \\
PowerGridworld \citep{biagioni2022powergridworld} & $\checkmark$ & -- & -- & -- & IEEE 13-bus distribution network & 3 (serial) \\
ExaPF / Argos \citep{schanen2020exapf,pacaud2022adjoint,donnot2026benchmark} & -- & -- & $\checkmark$ T & $\checkmark$ T & 70,000 buses & -- \\
SABLE \citep{park2026sable} & -- & -- & $\checkmark$ T & $\checkmark$ T & 25,000 buses & -- \\
gpusim2grid \citep{gpusim2grid2026,donnot2026benchmark} & -- & -- & $\checkmark$ T & $\checkmark$ T & 70,000 buses & -- \\
pgml \citep{dekoster2026pgml} & -- & -- & Not sparse & Not sparse & 4,096 buses & -- \\
PowerZooJax \citep{pan2026powerzoojax} & $\checkmark$ & $\checkmark$ & -- & -- & 141 buses & 12 (parallel, shared by type) \\
\textbf{\software} & $\checkmark$ & $\checkmark$ & $\checkmark$ T,D & $\checkmark$ T,D & \textbf{1,024,206 nodes} & \textbf{1,020,000} (per env, no parameter-sharing) \\
\bottomrule
\end{tabular}
\end{table*}

Multi-agent learning offers a promising solution. With appropriate (centralised) offline training in simulated power-grid environments, agents can coordinate online in a decentralised manner with little or no communication \citep{charbonnier2022scalable,zhou2026gradmap}.
Developing this framework, from training to evaluation, requires efficient software infrastructure that can accurately model the dynamics of real-world grid-edge flexibility problems at their actual scale. General
multi-agent reinforcement learning (MARL) frameworks such as JaxMARL already use just-in-time (JIT) compilation to support efficient end-to-end training on accelerators such as graphics processing units (GPUs) \citep{rutherford2024jaxmarl}. However, these frameworks focus on non-grid problems and do not address the specific computational challenges of training and evaluating millions of agents that are physically coupled through a large-scale power grid.

We identify four important dimensions for grid learning software.
First, the software architecture should
accommodate grid-edge coordination from the local level to the national level, because all the devices share the same power network spanning the whole country with close electrical coupling \citep{zhou2024aggregated}.
Second, the software should run both environment rollouts and policy optimisation
efficiently on GPUs end to end, because fragmented implementation can introduce CPU--GPU transfers that slow down the whole loop.
JaxMARL demonstrates such benefits and reported speedups of several thousand
times compared to its benchmark software~\citep{rutherford2024jaxmarl}.
Third, AC power flow, which models the power grid
in a quasi-steady state, must be implemented efficiently by exploiting network
sparsity. Power networks have sparse connectivity, so dense implementations can
waste substantial computational and memory  resources and can even make GPU implementation slower than sparse CPU implementations~\citep{zhou2017gpu}.
Fourth, differentiable environments enable more efficient and scalable learning
algorithms and should be included to facilitate large-scale grid-edge
coordination. SuperMimic demonstrated that learning with a differentiable world
model can reduce the GPU hours required for robotic learning by more than
1000 times~\citep{liao2026supermimic}.
In power grids, the AC power flow equations are provided analytically and the solution is locally differentiable with respect
to power injections at operating points where the local Jacobian is
nonsingular. However, applying reverse-mode automatic differentiation through
the iterative AC power flow solver can require substantial memory to store
intermediate states and slow down the process. Implicit differentiation avoids backpropagating through
these iterations by computing sensitivities at the converged solution directly.
Exploiting sparsity in the Jacobian and adjoint solve is important to further reduce
computational and memory costs for large networks.

Table~\ref{tab:software-features} compares relevant power system simulation and learning software along these four
dimensions. Each surveyed alternative lacks at least two and the demonstrated cases do not match the real-world problem scale.
We therefore present \software, a JAX-based platform that combines all four dimensions and is demonstrated on large-scale cases, with the
following contributions:
\begin{itemize}
\item \textbf{An extendable and general architecture demonstrated at large scale.}
\software{} provides a common software interface for environments that span local sites, individual distribution networks and coupled transmission and distribution networks. \software\ trains 1,020,000 agents without parameter sharing on a 1,024,206-node power network over 400 updates (614,400 environment steps) in 1.82\,h using four GH200 GPUs, reducing test cost by 12.57\% and
aggregate normalized constraint violation by 88.34\% versus a non-learning
baseline. This is the greatest scale demonstrated in existing literature and is comparable to Great Britain's whole power network at the lowest secondary substation level \citep{ofgem2024ed3}.
\item \textbf{End-to-end GPU JIT.}
Compiling the whole rollout and learner update keeps policy interaction and
AC power flow simulation efficiently on GPUs end to end, which increases throughput by up to $14.2\times$ compared with returning
to the CPU host for exchanges. \software\ does not JIT compile the whole training loop as JaxMARL did because we found almost no benefits beyond our level of compilation, and this enables more convenient logging and monitoring throughout training. \software\ also achieves 626.3--818.9$\times$
throughput speedup compared to a benchmark software EPyMARL that uses 100-worker parallel environment simulation on CPU.
\item \textbf{JAX-native sparse GPU-based AC power flow.}
We provide a JAX-native AC power flow solver that exploits sparse power network connectivity for
balanced transmission and three-phase unbalanced distribution simulation. With a single workstation-level NVIDIA RTX PRO 5000 Blackwell GPU, \software{} achieves speedups at batch sizes 1 and 100 of \(116\times\) and \(14\times\) over Numba-based pandapower on a 70,000-bus transmission network, and \(142\times\) and \(10\times\) over OpenDSS on an 853,503-node distribution network (100 persistent CPU workers for both baselines at batch size 100). Our implementation also achieves geometric mean speedups of $1.55\times$ and $1.26\times$ over NVIDIA cuDSS on transmission and distribution networks at batch size 100.
\item \textbf{Sparse implicit differentiation for more efficient learning.}
\software\ implicitly differentiates the exact AC power flow for both balanced transmission and unbalanced distribution networks while exploiting sparsity on GPUs, with backpropagation adding only 15.6\% and 48.9\% to the forward AC power flow time at batch size 100 for the 70,000-bus transmission network and the 853,503-node distribution
network, respectively, supporting more efficient multi-agent learning.
\end{itemize}

Code and documentation are available at \href{https://sageflex.org}{sageflex.org}.

\section{Problem modelling and software design}
\label{sec:design}

Power grid-edge flexibility coordination is unique in that 1) the number of controllable and flexible devices is vast, e.g., Great Britain's 2030 Holistic Transition pathway expects 11.3 million EVs, 2.3 million residential heat pumps and 0.98\,GW of domestic batteries~\citep{neso2025fes}, and 2) all these devices coexist in a physical network that shows physical coupling and constraints from the local site level to the district, town, city and national transmission levels. This calls for a software structure different from that of existing general MARL software, which is designed to fit only tens or hundreds of agents.

\subsection{Overall modelling design}

Grid-edge flexibility coordination can be large in scale and can have different variants depending on the specific regulatory frameworks and control objectives. However, in principle, all the different variants share a common backbone: each agent $i \in \mathcal{I}$ controls the power $p_{i,j,t}$ imported or exported at time step $t \in \mathcal{T}$ by each grid-edge device $j\in\mathcal J_i$ it manages. The net power injections of the different devices at different locations are then coupled through the physical power network. At each step, agent $i$ uses its policy $\pi_i$ to select power commands $\boldsymbol{a}_{i,t}\in\R^{n_{a,i}}$ for its devices based on its observation $\boldsymbol{o}_{i,t}\in\R^{n_{o,i}}$. The aim in SAGEflex is to train the decision policies of all $N$ agents to approximately solve the following mathematical optimisation problem over $T$ time steps~\citep{zhou2026gradmap}:
\begin{subequations}\label{eq:coordination}
\begin{align}
 & \min_{\pi_1,\ldots,\pi_N}\quad
 \mathbb E\!\left[\sum_{t\in\mathcal T}\sum_{i\in\mathcal I}
 C_i(\boldsymbol{p}_{i,t},d_{i,t},\boldsymbol{\tau}_{i,t})\right] \label{eq:coord-cost}\\
 & \text{subject to}\notag\\
 & \quad\boldsymbol{a}_{i,t}\sim\pi_i(\cdot\mid \boldsymbol{o}_{i,t}),
 \quad \forall\,i\in\mathcal I,\ t\in\mathcal T \label{eq:coord-policy}\\
 & \quad\begin{aligned}
 & (\boldsymbol{x}_{i,j,t+1},p_{i,j,t})=D_{ij}(\boldsymbol{x}_{i,j,t},\boldsymbol{a}_{i,t},\boldsymbol{w}_t),\\
 & \qquad\forall\,i\in\mathcal I,\ j\in\mathcal J_i,\ t\in\mathcal T
 \end{aligned} \label{eq:coord-device}\\
 & \quad\begin{aligned}
 & \boldsymbol{G}_{ij,t}(\boldsymbol{x}_{i,j,t},\boldsymbol{a}_{i,t},p_{i,j,t},\boldsymbol{x}_{i,j,t+1})\leq\boldsymbol{0},\\
 & \qquad\forall\,i\in\mathcal I,\ j\in\mathcal J_i,\ t\in\mathcal T
 \end{aligned} \label{eq:coord-device-limits}\\
 & \quad\boldsymbol{F}_t(\boldsymbol{p}_t,\boldsymbol{d}_t,\boldsymbol{v}_t,\boldsymbol{f}_t)=\boldsymbol{0},
 \quad \forall\,t\in\mathcal T \label{eq:coord-network}\\
 & \quad\boldsymbol{H}_t(\boldsymbol{v}_t,\boldsymbol{f}_t)\leq\boldsymbol{0},
 \quad \forall\,t\in\mathcal T. \label{eq:coord-limits}
\end{align}
\end{subequations}
The objective in \eqref{eq:coord-cost} is to cooperatively minimise all agents' expected total cost (equivalently, maximise expected total profit) over the decision steps $\mathcal T=\{1,\ldots,T\}$. In $C_i(\boldsymbol{p}_{i,t},d_{i,t},\boldsymbol{\tau}_{i,t})$, $\boldsymbol{\tau}_{i,t}$ represents the cost associated with power, $\boldsymbol{p}_{i,t}\in\R^{|\mathcal J_i|}$ gives the powers of agent $i$'s devices, and $d_{i,t}$ is its uncontrollable net load. This finite-horizon setup is common in power grid dispatch.

Equation~\eqref{eq:coord-device} models the dynamics of individual grid-edge devices. It takes the current state $\boldsymbol{x}_{i,j,t}\in\R^{n_{x,ij}}$, the agent's control action $\boldsymbol{a}_{i,t}$ and exogenous information $\boldsymbol{w}_t\in\R^{n_w}$ (such as outdoor temperature) as inputs and returns the actual device power $p_{i,j,t}$ at this step and the next device state $\boldsymbol{x}_{i,j,t+1}$. Equation~\eqref{eq:coord-device-limits} collects the constraints on control actions, actual power and device states. Equation~\eqref{eq:coord-network} models the network coupling among devices through the nonlinear AC load flow equations, and \eqref{eq:coord-limits} gives the constraints on the network states at each time step.

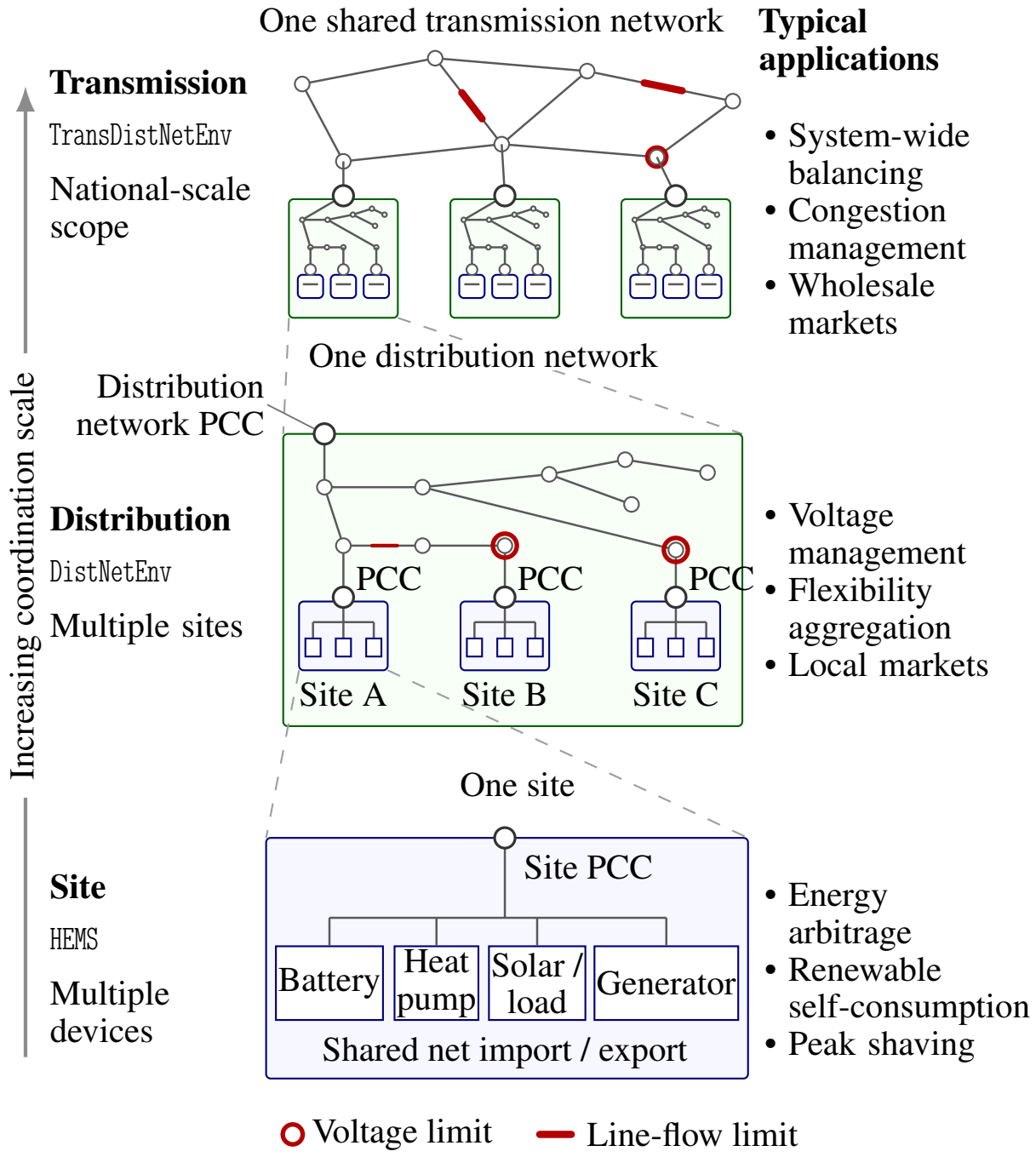
\begin{figure}[!htbp]
  \centering
\begin{tikzpicture}[
  x=14pt,y=19pt,font=\diagramfont,inner sep=.45pt,
  wire/.style={draw=black!65,line width=.47pt},
  bus/.style={circle,draw=black!65,fill=white,inner sep=1.15pt},
  pcc/.style={circle,draw=black!80,fill=white,inner sep=1.6pt,line width=.6pt},
  guide/.style={draw=black!38,dashed,line width=.4pt},
  voltage limit/.style={draw=red!70!black,line width=1pt},
  flow limit/.style={draw=red!70!black,line width=1.6pt,line cap=round},
  site/.style={draw=blue!48!black,fill=blue!3,rounded corners=1pt},
  distribution/.style={draw=green!38!black,fill=green!3,rounded corners=1pt},
  note/.style={anchor=west,align=left,text width=65pt,font=\diagramfont\raggedright},
  level/.style={anchor=west,align=left,text width=51pt,font=\diagramfont\raggedright},
  pics/site/.style={code={
    \draw[site] (-.7,-.85) rectangle (.7,-.05);
    \draw[wire] (0,0)--(0,-.29) (-.48,-.29)--(.48,-.29);
    \foreach \x in {-.48,0,.48} {
      \draw[wire] (\x,-.29)--(\x,-.48);
      \draw[draw=blue!48!black,fill=white] (\x-.12,-.69) rectangle (\x+.12,-.48);
    }
    \node[pcc] at (0,0) {};
  }},
  pics/distribution/.style={code={
    \draw[distribution] (-.86,-1.42) rectangle (.86,-.04);
    \draw[wire] (0,0)--(-.65,-.28)--(-.52,-.6)--(0,-.6)
      (-.65,-.28)--(-.25,-.28)--(.52,-.6)
      (-.25,-.28)--(.15,-.22)--(.45,-.15)--(.65,-.22)
      (.15,-.22)--(.5,-.35);
    \foreach \x/\y in {-.65/-.28,-.25/-.28,-.52/-.6,-.26/-.6,0/-.6,.52/-.6,.15/-.22,.45/-.15,.65/-.22,.5/-.35} {
      \node[circle,draw=black!65,fill=white,inner sep=.35pt] at (\x,\y) {};
    }
    \foreach \x/\y in {-.52/-.86,0/-.86,.52/-.86} {
      \draw[wire] (\x,-.6)--(\x,\y);
      \draw[site,fill=white] (\x-.2,\y-.33) rectangle (\x+.2,\y-.06);
      \node[circle,draw=black!65,fill=white,inner sep=.85pt] at (\x,\y) {};
      \draw[wire] (\x-.12,\y-.17)--(\x+.12,\y-.17);
    }
    \node[pcc] at (0,0) {};
  }}]
  \path[use as bounding box] (-.60,-.85) rectangle (16.05,12.91);
  \draw[-{Latex[length=2mm]},black!45,line width=.8pt] (-.27,.4)--(-.27,11.7);
  \node[rotate=90,fill=white,inner sep=4pt,font=\diagramfont]
    at (-.27,6) {Increasing coordination scale};
  \node[note,font=\diagramfont\bfseries\raggedright] at (11.27,12.20) {Typical\\applications};

  % Several copies of the middle-level unit share one meshed network.
  \begin{scope}[yshift=8pt]
  \node[level] at (.07,10.45) {\textbf{Transmission}\\[3pt]
    \diagramcode{TransDistNetEnv}\\[4pt]National-scale\\scope};
  \foreach \name/\x/\y in {t0/4.1/11.3,t1/6.2/11.6,t2/8.6/11.45,t3/10.9/11.1,t4/9.7/10.45,t5/7.25/10.6,t6/4.75/10.4} {
    \coordinate (\name) at (\x,\y);
  }
  \draw[wire] (t0)--(t1)--(t2)--(t3)--(t4)--(t5)--(t6)--(t0)
    (t1)--(t5) (t2)--(t5);
  \foreach \name in {t0,t1,t2,t3,t4,t5,t6} {\node[bus] at (\name) {};}
  % Strong branch marks and a lighter bus ring show the transmission emphasis.
  \draw[flow limit] (6.62,11.20)--(6.94,10.895);
  \draw[flow limit] (9.5,11.313)--(10.1,11.222);
  \draw[voltage limit,line width=.8pt] (t4) circle[radius=2.2pt];
  \node[font=\diagramfont,fill=white,inner sep=.55pt] at (7.09,12.05)
    {One shared transmission network};
  \foreach \x/\busname in {4.75/t6,7.3/t5,10/t4} {
    \draw[wire] (\busname)--(\x,10);
    \pic at (\x,10) {distribution};
  }
  \node[note] at (11.73,9.62) {\leavevmode\llap{\textbullet\ }System-wide\\balancing\\\leavevmode\llap{\textbullet\ }Congestion\\management\\
    \leavevmode\llap{\textbullet\ }Wholesale\\markets};

  \end{scope}
  % These guides enlarge one distribution network; they are not electrical connections.
  \draw[guide] (3.89,9.00)--(3.8,7.65) (5.61,9.00)--(11.05,7.65);
  \node[font=\diagramfont,fill=white,inner sep=.55pt] at (6.96,8.56) {One distribution network};

  % Sites connect at distinct buses of the same distribution network.
  \node[level] at (.07,6.0) {\textbf{Distribution}\\[3pt]\diagramcode{DistNetEnv}\\[4pt]
    Multiple sites};
  \draw[distribution] (3.8,4.25) rectangle (11.05,7.65);
  \draw[wire] (4.45,7.65)--(4.45,7.03)--(4.75,6.35)--(6.0,6.35)--(7.3,6.35)
    (4.45,7.03)--(6.0,7.03)--(10,6.3)
    (6.0,7.03)--(8,7.18)--(9.2,7.35)--(10.5,7.2)
    (8,7.18)--(9.3,6.83)
    (4.75,6.35)--(4.75,5.75) (7.3,6.35)--(7.3,5.75)
    (10,6.3)--(10,5.75);
  \node[pcc] (distribution-pcc) at (4.45,7.65) {};
  \node[anchor=east,align=right,font=\diagramfont] (pcc-label) at (3.55,7.99) {Distribution\\network PCC};
  \draw[black!55,line width=.35pt] (pcc-label.east) -- (distribution-pcc);
  \foreach \x/\y in {4.45/7.03,6.0/7.03,4.75/6.35,6.0/6.35,7.3/6.35,10/6.3,8/7.18,9.2/7.35,10.5/7.2,9.3/6.83} {\node[bus] at (\x,\y) {};}
  % Strong bus rings and a lighter branch mark show the distribution emphasis.
  \draw[voltage limit] (7.3,6.35) circle[radius=2.65pt];
  \draw[voltage limit] (10,6.3) circle[radius=2.65pt];
  \draw[flow limit,line width=.8pt] (5.2,6.35)--(5.6,6.35);
  \foreach \x/\name in {4.75/A,7.3/B,10/C} {
    \pic at (\x,5.75) {site};
    \node[font=\diagramfont,anchor=west,inner sep=.55pt] at (\x+.15,5.97) {PCC};
    \node[font=\diagramfont] at (\x,4.62) {Site \name};
  }
  \node[note] at (11.73,5.84) {\leavevmode\llap{\textbullet\ }Voltage\\management\\\leavevmode\llap{\textbullet\ }Flexibility\\aggregation\\
    \leavevmode\llap{\textbullet\ }Local markets};

  \draw[guide] (4.05,4.9)--(3.53,2.95) (5.45,4.9)--(11.14,2.95);
  \node[font=\diagramfont,fill=white,inner sep=.55pt] at (7.5,3.57) {One site};

  % Devices share a connection; HEMS does not model internal AC voltage drops.
  \node[level] at (.07,1.55) {\textbf{Site}\\[3pt]\diagramcode{HEMS}\\[4pt]
    Multiple\\devices};
  \draw[site] (3.53,.15) rectangle (11.14,2.95);
  \draw[wire] (7.3,2.95)--(7.3,2.02) (4.53,2.02)--(9.85,2.02);
  \node[pcc] at (7.3,2.95) {};
  \node[anchor=west,font=\diagramfont,inner sep=.55pt] at (7.55,2.61) {Site PCC};
  \foreach \x/\label in {4.53/Battery,6.22/{Heat\\pump},7.81/{Solar /\\load},9.85/Generator} {
    \node[draw=blue!48!black,fill=white,inner sep=.5pt,minimum width=18.5pt,minimum height=16.3pt,
      font=\diagramfont,align=center] (device) at (\x,1.26) {\label};
    \draw[wire] (\x,2.02)--(device.north);
  }
  \node[font=\diagramfont] at (7.3,.45) {Shared net import / export};
  \node[note] at (11.73,1.38) {\leavevmode\llap{\textbullet\ }Energy\\arbitrage\\\leavevmode\llap{\textbullet\ }Renewable\\self-consumption\\
    \leavevmode\llap{\textbullet\ }Peak shaving};
  \draw[voltage limit] (3.95,-.5) circle[radius=2.2pt];
  \node[anchor=west,font=\diagramfont] at (4.21,-.5) {Voltage limit};
  \draw[flow limit] (7.85,-.5)--(8.35,-.5);
  \node[anchor=west,font=\diagramfont] at (8.55,-.5) {Line-flow limit};
\end{tikzpicture}
  \caption{Three scales of grid-edge coordination in SAGEflex. Lines connect buses (circles). Red rings mark voltage limits. Red lines mark line flow limits.}
  \label{fig:curriculum}
\end{figure}

\subsection{Representative environments}

Problem \eqref{eq:coordination} sets up the environment common backbone. SAGEflex further provides three representative environments depending on the spatial scale of the grid-edge coordination, from the local-site level to the distribution network level up to the national transmission level, as can be seen in Figure 1. The core differences among the three scales are the gradually increasing problem scales (the number of devices and agents and the size of networks), and the different power network characteristics. In particular, the transmission network connects large-scale generation and demand at a national scale, while the distribution network delivers power to individual users in a local area. These different purposes also give the two networks different characteristics: transmission networks typically operate at high voltages (e.g., above 100\,kV) to reduce losses over long distances, use meshed structures for reliability, and are typically assumed to operate under balanced three-phase conditions (allowing a single-phase equivalent model with one electrical node per bus). Transmission networks typically have low resistance-to-reactance (\(R/X\)) ratios, and active power transfers are often constrained by thermal line limits, although voltage limits also apply and are often addressed with voltage compensation devices. Distribution networks usually have ring or radial structures to balance cost and reliability, operate at medium or low voltages (e.g., below 100\,kV), and often have unbalanced demand across the three phases, requiring three-phase modelling (with one electrical node per modelled phase, giving up to three nodes per bus). Distribution networks generally have higher \(R/X\) ratios, making voltage magnitudes more sensitive to changes in active power injections~\citep{wang2018decentralised}. Voltage constraints are therefore particularly important when coordinating grid-edge devices in distribution networks. At the site level, flexible devices may also share a limited grid connection, coupling their decisions even when the internal electrical network is neglected. SAGEflex thus provides three environments that consider the varying network characteristics across scales.

\noindent\textbf{HEMS} (home energy management system) coordinates devices in one home behind a shared point of common coupling (PCC). The same formulation applies to other sites, such as electric vehicle charging stations and commercial buildings, when the internal network state can be neglected. The only coupling among agents comes from the shared PCC import and export limits $\bar P^{\rm imp}$ and $\bar P^{\rm exp}$, respectively: $-\bar P^{\rm exp}\leq P_t^{\rm PCC}\leq\bar P^{\rm imp}.$
Agents share connection capacity and incur energy and device costs.

\noindent\textbf{DistNetEnv} connects sites along a local distribution network. At this scale, the upper-level transmission network can be considered as an infinite power source and we only focus on the internal constraints of the distribution network. Given
controllable device powers $\boldsymbol{p}_t$ and uncontrollable net loads $\boldsymbol{d}_t$, the environment solves nonlinear power flow equations for the voltages $\boldsymbol{v}_t$ at each node and the flows $\boldsymbol{f}_t$ over each line: $ \boldsymbol{F}_{\rm D}\bigl(\boldsymbol{p}_t, \boldsymbol{d}_t, \boldsymbol{v}_t, \boldsymbol{f}_t\bigr)= \boldsymbol{0}.$
Distribution networks are more voltage-constrained, and therefore \textbf{DistNetEnv} by default aims to ensure that the voltage magnitude at each node is regulated within limits at all time steps. The power flow outputs also make it straightforward to add line flow constraints.

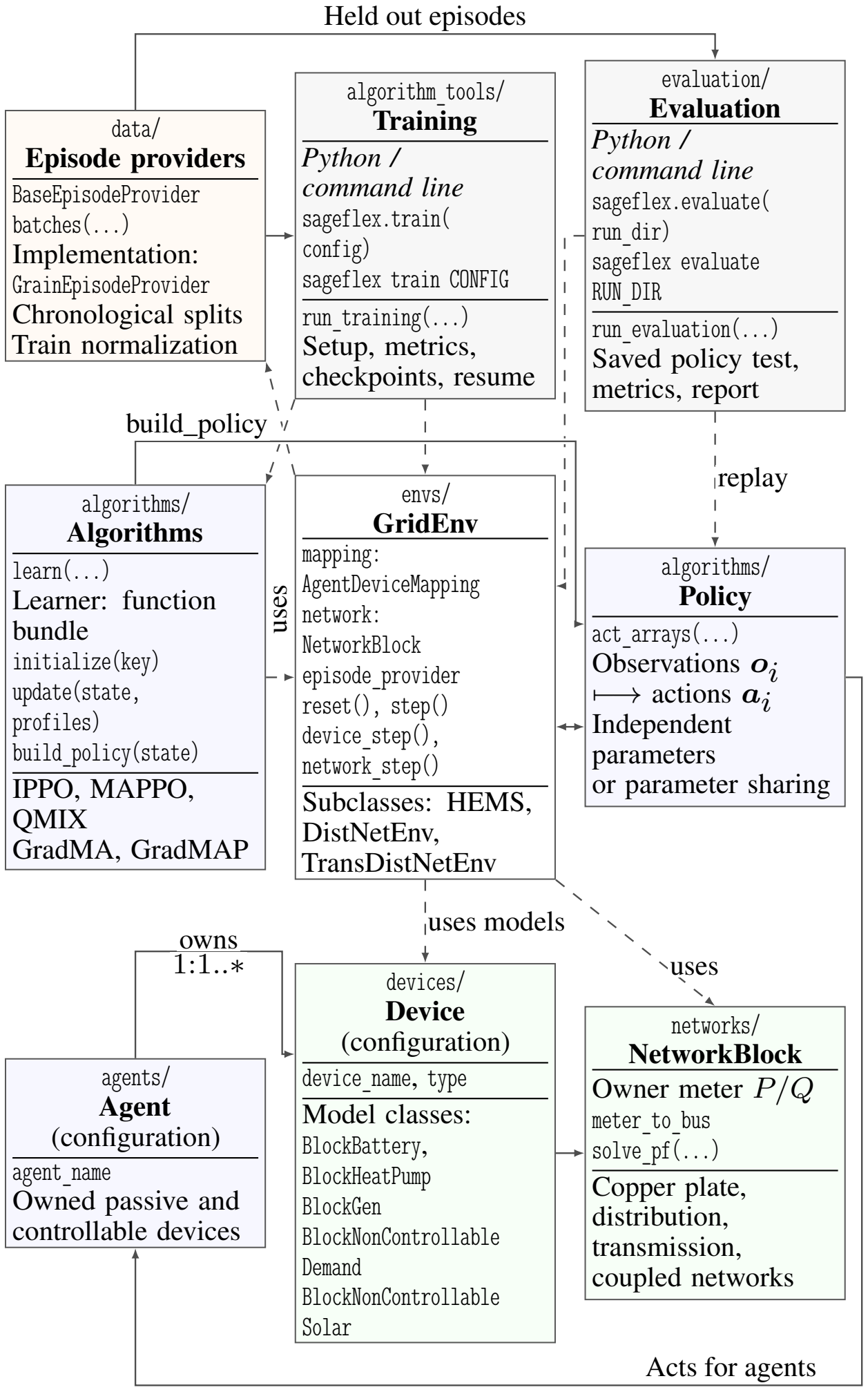
\begin{figure}[!t]
  \centering
\begin{tikzpicture}[
  x=1pt,y=-1.037pt,
  uml/.style={draw=black!65,fill=white,text width=67pt,inner sep=1.9pt,
    align=left,font=\diagramfont\hyphenpenalty10000\relax,line width=.38pt},
  relation/.style={-{Latex[length=2.8pt]},draw=black!70,line width=.44pt},
  uses/.style={relation,dashed},
  bridge/.style={preaction={draw=white,line width=1.6pt}},
  lab/.style={font=\diagramfont,align=center,fill=white,inner sep=.55pt}]
  \node[uml,fill=orange!4] (data) at (36,56) {
    \centering\diagramcode{data/}\par\textbf{Episode providers}\par\vspace{1.4pt}\hrule\vspace{1.4pt}
    \raggedright\diagramcode{BaseEpisodeProvider}\\
    \diagramcode{batches(\ldots)}\\
    Implementation:\\\diagramcode{\diagramfont GrainEpisodeProvider}\\
    Chronological splits\\
    Train normalization
  };
  \node[uml,fill=black!3] (training) at (115,56) {
    \centering\diagramcode{algorithm\_tools/}\par\textbf{Training}\par\vspace{1.4pt}\hrule\vspace{1.4pt}
    \raggedright\textit{Python /\\command line}\\
    \diagramcode{sageflex.train(\\config)}\\
    \diagramcode{sageflex train CONFIG}\par\vspace{1.4pt}\hrule\vspace{1.4pt}
    \diagramcode{run\_training(\ldots)}\\
    Setup, metrics, checkpoints, resume
  };
  \node[uml,fill=black!3] (evaluation) at (194,56) {
    \centering\diagramcode{evaluation/}\par\textbf{Evaluation}\par\vspace{1.4pt}\hrule\vspace{1.4pt}
    \raggedright\textit{Python /\\command line}\\
    \diagramcode{\diagramfont sageflex.evaluate(\\run\_dir)}\\
    \diagramcode{sageflex evaluate RUN\_DIR}\par\vspace{1.4pt}\hrule\vspace{1.4pt}
    \diagramcode{run\_evaluation(\ldots)}\\
    Saved policy test, metrics, report
  };

  \node[uml,fill=blue!3] (algorithm) at (36,172) {
    \centering\diagramcode{algorithms/}\par\textbf{Algorithms}\par\vspace{1.4pt}\hrule\vspace{1.4pt}
    \raggedright\diagramcode{learn(\ldots)}\\
    Learner: function\\bundle\\
    \diagramcode{initialize(key)}\\
    \diagramcode{update(state,\\profiles)}\\
    \diagramcode{build\_policy(state)}\par\vspace{1.4pt}\hrule\vspace{1.4pt}
    IPPO, MAPPO, QMIX\\
    GradMA, GradMAP
  };
  \node[uml] (env) at (115,172) {
    \centering\diagramcode{envs/}\par\textbf{GridEnv}\par\vspace{1.4pt}\hrule\vspace{1.4pt}
    \raggedright\diagramcode{mapping:\\AgentDeviceMapping}\\
    \diagramcode{network:\\NetworkBlock}\\
    \diagramcode{\diagramfont episode\_provider}\\
    \diagramcode{reset(), step()}\\
    \diagramcode{device\_step(),\\network\_step()}\par\vspace{1.4pt}\hrule\vspace{1.4pt}
    Subclasses: HEMS,\\DistNetEnv,\\
    TransDistNetEnv
  };
  \node[uml,fill=blue!3] (policy) at (194,172) {
    \centering\diagramcode{algorithms/}\par\textbf{Policy}\par\vspace{1.4pt}\hrule\vspace{1.4pt}
    \raggedright\diagramcode{act\_arrays(\ldots)}\\
    Observations $\boldsymbol{o}_i$ $\longmapsto$ actions $\boldsymbol{a}_i$\\
    Independent\\parameters\\
    or parameter sharing
  };

  \node[uml,fill=blue!3] (agent) at (36,297) {
    \centering\diagramcode{agents/}\par\textbf{Agent} (configuration)\par\vspace{1.4pt}\hrule\vspace{1.4pt}
    \raggedright\diagramcode{agent\_name}\\
    Owned passive and controllable devices
  };
  \node[uml,fill=green!3] (device) at (115,297) {
    \centering\diagramcode{devices/}\par\textbf{Device} (configuration)\par\vspace{1.4pt}\hrule\vspace{1.4pt}
    \raggedright\diagramcode{device\_name}, \diagramcode{type}\par\vspace{1.4pt}\hrule\vspace{1.4pt}
    Model classes:\\
    \diagramcode{BlockBattery},\\\diagramcode{BlockHeatPump}\\
    \diagramcode{BlockGen}\\
    \diagramcode{\diagramfont BlockNonControllable\\Demand}\\
    \diagramcode{\diagramfont BlockNonControllable\\Solar}
  };
  \node[uml,fill=green!3] (network) at (194,297) {
    \centering\diagramcode{networks/}\par\textbf{NetworkBlock}\par\vspace{1.4pt}\hrule\vspace{1.4pt}
    \raggedright Owner meter $P/Q$\\
    \diagramcode{meter\_to\_bus}\\
    \diagramcode{solve\_pf(\ldots)}\par\vspace{1.4pt}\hrule\vspace{1.4pt}
    Copper plate, distribution,\\
    transmission,\\coupled networks
  };

  \draw[relation] (data.east)--(training.west);
  \draw[relation] (data.north)--(36,3)--node[lab,above]{Held out episodes}(194,3)--(evaluation.north);
  \draw[uses] (training.south)--(env.north);
  \draw[uses] (algorithm.east)--(env.west);
  \node[lab,rotate=90] at (75.5,154) {uses};
  \draw[uses] (env.north west)--(data.south east);
  \draw[uses,bridge] (training.south west)--(algorithm.north east);
  \draw[uses] (evaluation.south)--node[lab,right]{replay}(policy.north);
  \draw[uses] (evaluation.west)--(153,56)--(153,148)--(env.east |- 0,148);
  \draw[relation,bridge] (algorithm.north)--(36,110)--node[lab,above,pos=.14]{build\_policy}(156,110)--(156,158)--(policy.west |- 0,158);
  \draw[relation,{Latex[length=2.8pt]}-{Latex[length=2.8pt]}]
    (env.east |- 0,185)--(policy.west |- 0,185);
  \draw[uses] (env.south)--node[lab,right]{uses models}(device.north);
  \draw[uses] (env.south east)--node[lab,right,pos=.7]{uses}(network.north);
  \draw[relation] (agent.north)--(36,244)--node[lab,above]{owns}
    node[lab,below]{$1{:}1..*$}(76,244)--(76,271)--(device.west |- 0,271);

  \draw[relation] (device.east)--(network.west);
  \draw[relation,bridge] (policy.east)--(234,172)--(234,358)--
    node[lab,above,pos=.18]{Acts for agents}(36,358)--(agent.south);
\end{tikzpicture}
  \caption{UML-style class diagram of SAGEflex. The boxes group classes and functions by source folder. Solid arrows show data flow, ownership or control. Dashed arrows show dependencies.}
  \label{fig:core-uml}
\end{figure}

\begin{figure}[!t]
  \centering
\begin{tikzpicture}[
  x=1pt,y=-1.070pt,
  block/.style={draw=black!55,rounded corners=1pt,fill=white,align=center,
    text width=66pt,inner sep=1.2pt,minimum height=26pt,font=\diagramfont},
  flow/.style={-{Latex[length=3pt]},line width=.45pt,draw=black!65},
  lab/.style={font=\diagramfont,fill=white,inner sep=.6pt,align=center}]
  \node[draw=black!45,fill=black!1,rounded corners=2pt,
    minimum width=226pt,minimum height=173.34pt] at (119,119.5) {};
  \node[lab,font=\diagramfont\bfseries] at (49,38.5)
    {Numerical update: \diagramcode{jit}};
  \node[block] (config) at (44,14) {Python configuration\\Devices and network\\Learner settings};
  \node[block] (data) at (119,14) {Verified profiles\\Chronological splits};
  \node[block] (build) at (194,14) {Build environment\\Fit training\\normalization};
  \draw[flow] (config)--(data);
  \draw[flow] (data)--(build);
  \node[block,text width=117pt,minimum height=18pt] (reset) at (119,55)
    {Episode arrays and random inputs\\Reset environments};
  \draw[flow] (build.south)|-(reset.east);
  \node[lab] at (159,71)
    {Within GPU: \diagramcode{vmap}\quad Across GPUs: \diagramcode{shard\_map}};
  \node[draw=blue!50,fill=blue!3,rounded corners=1pt,
    minimum width=221pt,minimum height=92.02pt] (rollout) at (119,124) {};
  \node[lab,font=\diagramfont\bfseries,text=blue!45!black]
    at (159,81) {Rollout time: \diagramcode{scan}};
  \node[block] (policy) at (44,101) {Policy (\diagramcode{vmap})\\Observe $\boldsymbol{o}_t$, sample $\boldsymbol{a}_t$};
  \node[block] (device) at (119,101) {Device dynamics\\Aggregate\\meter power\\\diagramcode{device\_step}};
  \node[block] (network) at (194,101) {Adaptive power flow\\\diagramcode{while\_loop}\\\diagramcode{network\_step}};
  \node[block] (signals) at (119,143.5) {Reward, cost,\\constraints\\Next observation\\$\boldsymbol{o}_{t+1}$\\Episode done flag};
  \node[block] (state) at (194,143) {Next physical state\\ \diagramcode{build\_state}};
  \draw[flow] (reset.south -| 74,0)--(74,70)--(44,70)--(policy.north);
  \draw[flow] (policy)--(device);
  \draw[flow] (device)--(network);
  \draw[flow] (network)--(state);
  \draw[flow] (state)--(signals);
  \draw[flow] (signals.west)-|(policy.south);
  \node[lab] at (45,149) {Next time step};
  \node[block,fill=green!4,text width=130pt,minimum height=19pt] (learn) at (119,187)
    {Loss, gradients and optimizer steps\\Update policy parameters};
  \draw[flow] (signals.south)--node[lab,right,pos=.57]{Collected trajectory}(learn.north);
  \node[block,text width=130pt,minimum height=19pt] (saved) at (119,217)
    {CPU: save metrics and checkpoints\\Validate at configured intervals};
  \node[block,text width=130pt,minimum height=19pt] (test) at (119,249)
    {Evaluate selected policy on test data\\Scores, dispatch and plots};
  \draw[flow] (learn)--(saved);
  \draw[flow] (saved.west)--(.5,217)--(.5,55)--(reset.west);
  \node[lab,above] at (27,217) {Next update};
  \draw[flow] (saved)--node[lab,right]{After training}(test);
\end{tikzpicture}
  \caption{Program flow for training and evaluation. }
  \label{fig:execution}
\end{figure}
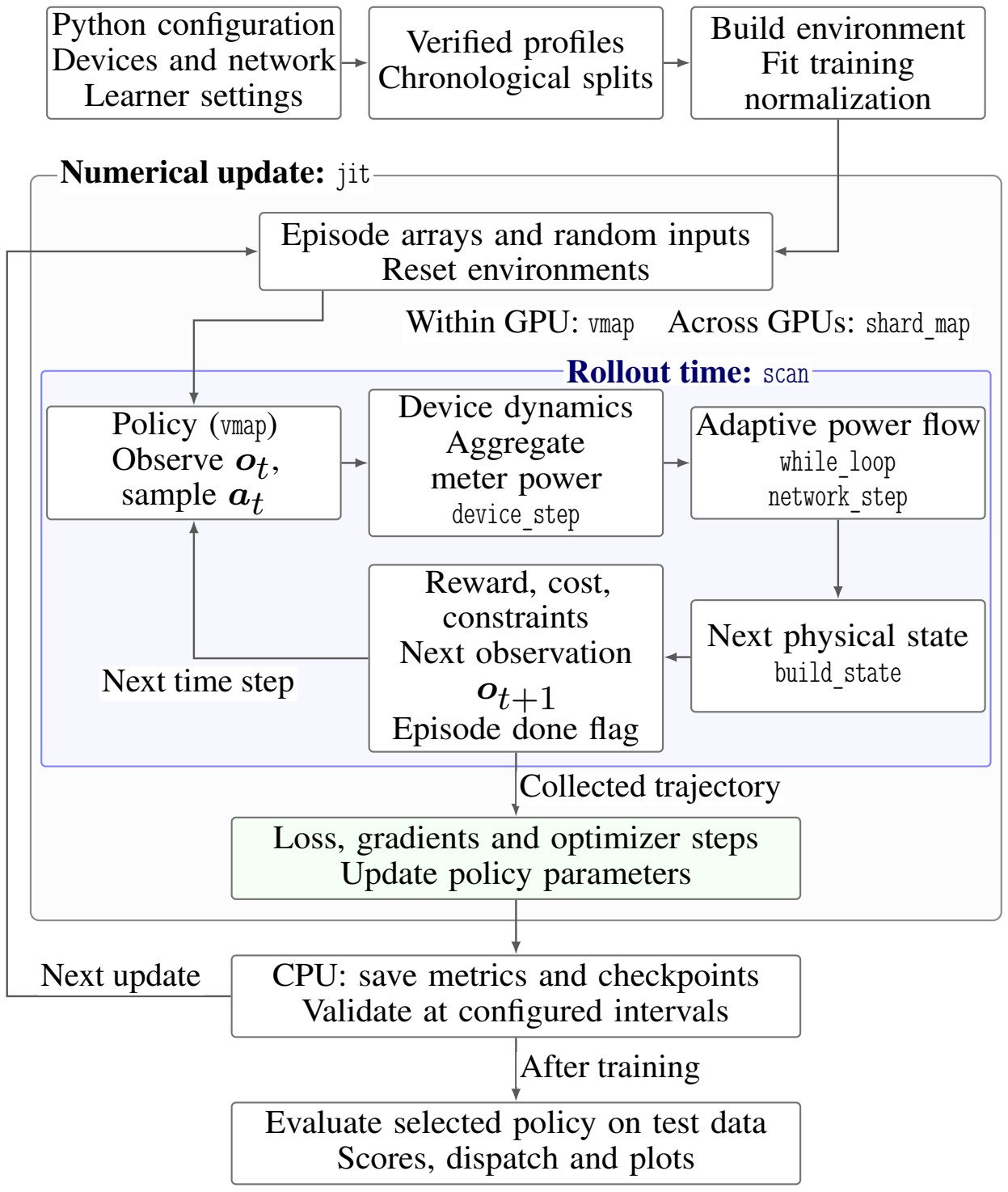

\noindent\textbf{TransDistNetEnv} models the highest level of grid-edge coordination at the national scale. Grid-edge devices at several distribution networks are connected to different substations of a transmission network. We consider both transmission network states and downstream distribution network states. We approximate the transmission--distribution connection points as PV buses with fixed voltage magnitudes. We can then solve the distribution network AC power flow equations first, followed by the transmission network power flow equations. This setup is possible because voltage regulation devices can maintain voltage magnitudes at selected buses in the transmission network. For example, the Tennessee Valley Authority uses switched capacitor banks to regulate substation voltages ~\citep{frye2011capacitor}. At the UK's Camborne 132/33~kV substation, a switchable 20~MVAr capacitor bank supports the 33~kV bus voltage during high demand~\citep{wpd2018powerquality}. Existing research on transmission-distribution coordination also assumes fixed voltage magnitudes for the transmission-distribution connection points \citep{xia2025integrating}. Changes in power injections from individual distribution networks affect voltage magnitudes at other transmission buses and power flows throughout the transmission network. These shared network constraints couple the decisions of agents across different distribution networks. Compared to DistNetEnv, TransDistNetEnv additionally tries to enforce transmission line flow limits, and users can evaluate transmission node voltage constraint violation as well.

Users can solve both networks together if the combined model fits one solver. For a balanced equivalent, users can import a single pandapower model with \texttt{TransmissionNetwork.from\_pandapower} and call \texttt{solve\_pf}. For an unbalanced model, they can encode the combined network as a three-phase distribution case with supported wye or delta loads.

\subsection{Software architecture and end-to-end compiled execution}

The UML-style class diagram in Figure~\ref{fig:core-uml} shows how \software{} separates learning algorithms, agents, devices and power network models through common interfaces. This allows researchers to develop new learning algorithms independently of the underlying physical models and reuse the same device models across different problem scales, facilitating customisation and future development and maintenance.

Importantly, these independently defined components can
be compiled together into a single JAX program to achieve strong computational performance. As shown in Figure~\ref{fig:execution}, \texttt{sageflex.train}
compiles rollout and learning together using \texttt{jax.jit}. Within each GPU update, \texttt{jax.lax.scan} advances the rollout with fixed policy parameters. The learner then uses the collected trajectory to update the policy parameters. Within each GPU, \texttt{jax.vmap} batches compatible policies and environments. Across GPUs, \software{} distributes complete environments using \texttt{jax.shard\_map} and combines gradients before the optimiser step. The CPU manages validation and saves metrics, checkpoints and
experiment metadata. Training can resume from a checkpoint. \texttt{sageflex.evaluate} tests saved policies on held-out episodes. 
% Plotting tools visualise dispatch and network topology.

\subsection{Sparse distribution and transmission power flow}
\label{sec:power-flow}

To solve the nonlinear AC power flow equations~\eqref{eq:coord-network}, SAGEflex uses Newton--Raphson for transmission networks and Z-Bus for unbalanced three-phase distribution networks. Both algorithms repeatedly solve linear systems. To avoid wasting GPU computation and memory on zero entries, we exploit the sparse connectivity of power networks in the iterative process of solving these linear systems.

JAX has limited support for sparse direct solves. Although \texttt{spineax} \citep{viljoen2026scaling} provides an interface to NVIDIA cuDSS for solving sparse systems, it only supports NVIDIA GPUs. \texttt{sparsax} \citep{knaap2026sparsax} provides KLU integration, but only for CPUs. 

For SAGEflex, we developed our own sparse direct solver using native JAX operators to retain support for accelerators from different vendors. The core principle is block elimination that converts the original large-scale sparse system solve into staged, parallel small systems that can be handled by JAX-native dense linear system solvers.

\subsection{Differentiable simulation and learning}
\label{sec:differentiable-simulation}

Differentiable AC power flow supports more efficient and scalable multi-agent learning by
giving agents the exact gradient of the training objective with respect to their actions.
The difficulty is that the nonlinear AC power flow equations are solved in an iterative manner. Applying reverse-mode
automatic differentiation to these iterations will lead to significant computational and memory challenges. We therefore differentiate the AC power flow equations implicitly at the converged solution. This adjoint method requires us to solve another sparse linear system~\citep{zhou2026gradmap}. We use the approach described in Section~\ref{sec:power-flow}.

\subsection{Data}

\software\ verifies time series data. Its episode provider uses Grain, a Python data loading library, to batch episodes for parallel environments. The provider splits episodes chronologically into training, validation and test sets. Shuffling and normalisation fitting are restricted to training data, preserving temporal order within episodes.

The example dataset supplied with \software{} by default combines demand profiles from 20 households in the Customer-Led Network Revolution (CLNR) smart meter trial~\citep{wardle2014clnr} with Oxford solar and outdoor temperature profiles from Renewables.ninja and Octopus Agile import and export tariffs. Users can replace any subset of the default profiles with custom CSV files or import synthetic demand and solar generation from the integrated Home Electricity Data Generator (HEDGE)~\citep{charbonnier2024hedge}.

\section{Evaluation and case studies}
\label{sec:evaluation}

Case studies are presented which demonstrate each of the main features of \software{}. The complete code and configurations for each case study are in the \path{demonstration_projects/} directory of the SAGEflex repository.

\subsection{Changes in dispatch patterns under different network constraints}
\label{sec:environment-results}

% \begin{figure}[tb]
%   \centering
%   \includegraphics[width=\linewidth]{figures/environment-coupling/learning.pdf}
%   \caption{Learning with grid penalties enabled for one training seed.
%   Training shows trailing means over five updates of 500 episodes, while
%   validation is unsmoothed and deterministic with reset seed 101. Dotted
%   lines identify selected checkpoints rather than early stopping.
%   Violation sums normalised device and network magnitudes.}
%   \label{fig:environment-learning}
% \end{figure}

\begin{figure}[!t]
  \centering
\includegraphics[width=\linewidth]{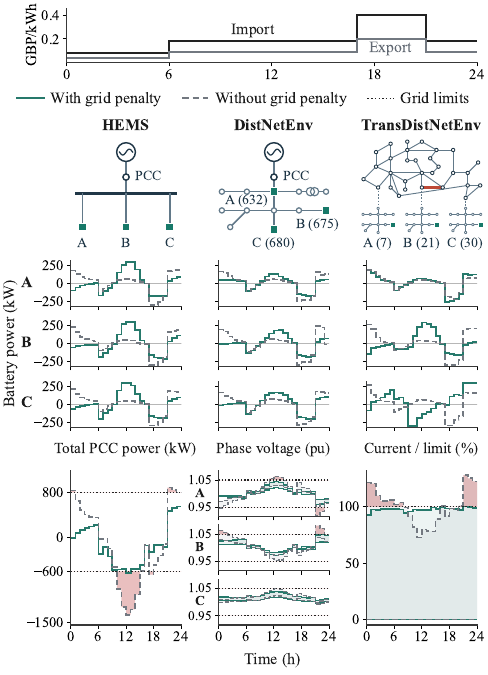}
  \caption{Battery dispatch on the first test day for policies trained with and without the grid penalty. Positive power means charging. Below the battery panels, the columns show PCC power, voltage by phase and line current as a percentage of its limit. Bands span the monitored nodes or lines. Red shading shows where a limit is exceeded.}
  \label{fig:environment-dispatch}
\end{figure}

We first illustrate how network constraints lead to different dispatch patterns in the three SAGEflex environments. Figure~\ref{fig:environment-dispatch} shows the dispatch of three batteries under policies trained with and without the grid constraint penalty in HEMS, DistNetEnv and TransDistNetEnv. In HEMS, the shared PCC import/export limit leads to similar shifts in the charging and discharging patterns of all three batteries. In DistNetEnv, batteries B and C connected to the downstream of a radial distribution network increase their midday charging power more than the upstream battery A in response to the voltage limit. In TransDistNetEnv, battery A changes little at midday, while B and C respond to the line current limit in opposite directions. B shifts towards charging and C towards discharging. These differences across network levels highlight the importance of separating the three representative environments in SAGEflex.

\subsection{End-to-end JIT throughput}
\label{sec:cs1}

\begin{figure}[!t]
  \centering
\includegraphics[width=\linewidth]{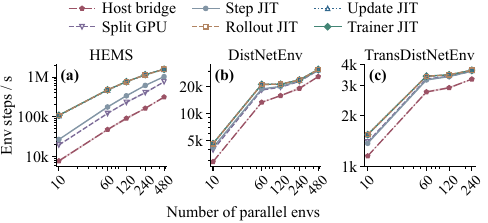}
  \caption{GPU training throughput in HEMS (10 agents), DistNetEnv (100 agents on IEEE123) and TransDistNetEnv (1,000 agents across ten IEEE123 distribution networks connected to one IEEE 118-bus transmission network). ``Host bridge'' runs the policy and environment
separately and returns actions and observations through CPU memory at each
step. ``Split GPU'' keeps the programs separately compiled while leaving those arrays
on the GPU. ``Step JIT'' compiles one interaction step between the agents and the environment, and ``Rollout JIT'' extends the compilation to the whole rollout. ``Update JIT'' (the current SAGEflex default) adds the loss calculation and optimiser step, while ``Trainer JIT'' compiles 10 such updates. The throughput is based on the 10 policy updates (the number of environment steps is 960 times the number of parallel environments). Shading shows one standard deviation across three seeds.}
\label{fig:cs1-jit-boundaries}
\end{figure}

Figure~\ref{fig:cs1-jit-boundaries} compares six configurations that differ in how much of the training process is compiled together. The caption summarises each configuration. With ten parallel environments, Trainer JIT achieves
$14.23\times$, $1.59\times$ and $1.34\times$ the throughput of Host bridge in HEMS, DistNetEnv and TransDistNetEnv, respectively. Even compared with Split GPU, which already keeps data exchanges on the GPU, the corresponding speedups are $5.64\times$, $1.18\times$ and $1.11\times$. Compiling these operations together reduces CPU dispatches
and allows JAX to fuse kernels and optimise across simulation steps. Performance gains beyond Rollout JIT are marginal, so SAGEflex defaults to Update JIT, allowing logging after each update.

\Needspace{9\baselineskip}

\begin{figure}[!t]
  \centering
\includegraphics[width=\linewidth]{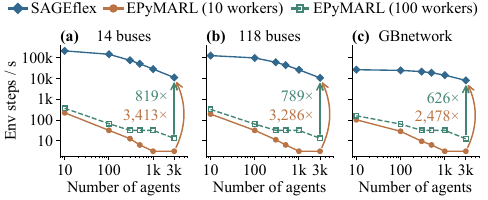}
  \caption{IPPO training throughput on three transmission networks. Labels give the SAGEflex speedup over EPyMARL with 10 and 100 CPU workers at 3,000 agents. CPU throughput includes startup time and steps from partial rollouts. GPU timing starts after warmup.}
\label{fig:cs1-epymarl-workers}
\end{figure}

Figure~\ref{fig:cs1-epymarl-workers} compares the full SAGEflex implementation with EPyMARL, a commonly used MARL framework. At 3,000 agents, SAGEflex achieves $818.9\times$, $788.6\times$ and $626.3\times$ the throughput of EPyMARL with 100 persistent CPU workers on the 14-bus, 118-bus and 2,224-bus GB networks, respectively.

\subsection{Sparse GPU AC power flow}
\label{sec:cs2}

\begin{figure}[!t]
  \centering
\includegraphics[width=\linewidth]{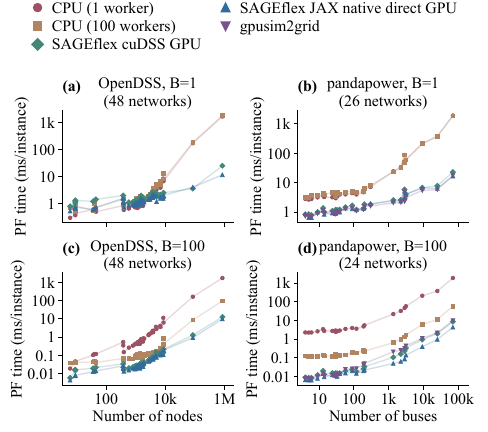}
  \caption{AC power flow time per instance for distribution networks (left) and transmission networks (right). The batch contains one instance (top) or 100 (bottom). Lines connect fully converged cases in order of network size. The gpusim2grid series uses cuDSS as their default stable solver. The GPU was a single NVIDIA RTX PRO 5000 Blackwell. The recorded CPU model was AMD EPYC 7453.}
\label{fig:cs2-forward}
\end{figure}

We compare SAGEflex's JAX-native sparse GPU power flow solvers with two widely used CPU solvers: Numba-accelerated pandapower for transmission networks~\citep{thurner2018pandapower} and OpenDSS for distribution networks~\citep{opendss}. \citet[Fig.~3]{thurner2018pandapower} found that pandapower
outperformed MATPOWER on medium and large networks. 
% The 27 transmission networks include ACTIVSg25k and ACTIVSg70k~\citep{birchfield2017structural,birchfield2018convergence}. 
Figure~\ref{fig:cs2-forward} reports median time per instance at batch sizes $B=1$ and $100$, using one and 100 persistent workers for CPU solvers. The GPU is a single NVIDIA RTX PRO 5000 Blackwell. 

At $B=1$, SAGEflex outperforms pandapower by $60.00\times$ on a 25,000-bus transmission network and $115.97\times$ on the largest 70,000-bus transmission network, and OpenDSS by $141.84\times$ on the largest 853,503-node distribution network. At $B=100$, SAGEflex's JAX-native solver outperforms the 100-worker CPU baselines on all 24 transmission and 48 distribution networks shown, with a $13.57\times$ speedup on the largest 70,000-bus transmission network and $9.76\times$ on the largest distribution network.

We also compared SAGEflex's JAX-native solver against NVIDIA's cuDSS integrated into SAGEflex through \texttt{spineax}. Surprisingly, at $B=1$, our JAX-native solver is faster in 22 of 26 transmission cases and 47 of 48 distribution cases, with geometric mean speedups of $1.13\times$ and $1.33\times$, respectively. At $B=100$, it outperforms cuDSS in all 24 transmission and 48 distribution cases, with geometric mean speedups of $1.55\times$ and $1.26\times$, respectively.

We further compared SAGEflex with gpusim2grid 0.4.0, an open-source sparse GPU solver for transmission power flow that uses CUDA and cuDSS (its default linear solver), restricting its use to NVIDIA GPUs~\citep{gpusim2grid2026,donnot2026benchmark}.
For each network and batch size, we determined the required iteration count in advance for gpusim2grid's fixed-iteration mode, giving it an informational advantage. SAGEflex can instead stop as soon as the power flow converges. The geometric mean speedups of SAGEflex over gpusim2grid are $0.95\times$ at $B=1$ and $1.66\times$ at $B=100$. These results demonstrate the leading performance of our software implementation. Appendix~\ref{app:complete-results} provides the full results, timing protocols and experimental setups.

\subsection{Sparse implicit gradients and differentiable learning}
\label{sec:learning}

This section reports the time required for sparse implicit differentiation of power flow in SAGEflex, as described in Section~\ref{sec:differentiable-simulation}. At batch size 100, computing the load gradient with our native JAX solver adds 15.6\% to the forward power flow time on the largest transmission network and 48.9\% on the largest distribution network. At this batch size, the maximum overheads across fully converged networks are 26.0\% and 75.2\%, respectively. To assess accuracy, we compare against finite difference estimates from pandapower and OpenDSS. The largest normalised difference in directional derivatives is $2.01\times10^{-5}$. Appendix~\ref{app:joint-direct} provides the full results.

To illustrate the benefits of differentiable learning, we compare IPPO, MAPPO~\citep{yu2022ppo}, QMIX~\citep{rashid2018qmix}
and the gradient-based multi-agent learning algorithm GradMAP~\citep{zhou2026gradmap}. Figure~\ref{fig:cs3-samples} (Appendix~\ref{app:additional-figures}) shows that GradMAP reduces validation cost and constraint violations in fewer environment steps than the standard MARL methods across all three environments.

% \begin{table}[tb]
% \centering
% \caption{CS3 held out performance across three training seeds. Each entry gives
% the percentage cost reduction relative to the same seed, validation selected
% IPPO policy, followed by mean aggregate normalised violation (V). Greater
% reduction and smaller V are preferable. Constraint sets differ across columns.}
% \label{tab:cs3-test}
% \small
% \begin{tabular}{lrrr}
% \toprule
% Method & HEMS & DistNetEnv & TransDistNetEnv \\
%  & Reduction / V & Reduction / V & Reduction / V \\
% \midrule
% IPPO & 0.00\% / 0.1796 & 0.00\% / 0.1802 & 0.00\% / 0.4058 \\
% MAPPO & 5.11\% / 0.2281 & 7.94\% / 0.1506 & 13.56\% / 0.2430 \\
% QMIX & -17.83\% / 1.1853 & -18.34\% / 1.2779 & -10.68\% / 1.3479 \\
% GradMA & 1.18\% / 0.1210 & 1.52\% / 0.1225 & 8.04\% / 0.2132 \\
% GradMAP & 22.58\% / 0.0270 & 22.74\% / 0.0242 & 27.49\% / 0.1153 \\
% \bottomrule
% \end{tabular}
% \end{table}

\Needspace{5\baselineskip}
\subsection{Million agent learning on a million node network}
\label{sec:million}

\begin{figure}[!t]
  \centering
\includegraphics[width=\linewidth]{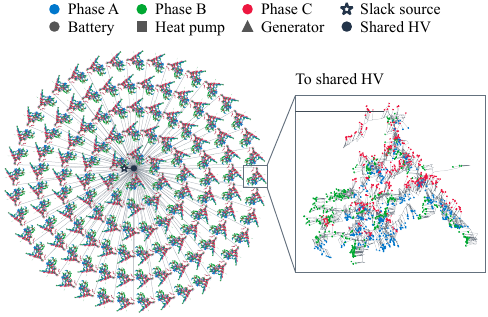}
  \caption{Network for the million-agent experiment. The 120 IEEE8500 distribution networks share a high voltage bus connected to the slack bus through a common source impedance, which electrically couples all 120 networks. The inset shows one distribution network. Colour identifies the phase and marker shape identifies the device type.}
  \label{fig:cs4-million-topology}
\end{figure}

This section demonstrates the scalability of SAGEflex by training 1,020,000 agents without parameter sharing on a 1,024,206-node network using four GH200 GPUs. Figure~\ref{fig:cs4-million-topology} illustrates the network topology. Training takes 1.82 hours for 400 updates (614,400 environment steps), averaging 93.57 environment steps per second. Figure~\ref{fig:cs4-million-training} (Appendix~\ref{app:additional-figures}) shows the training curves. Across 31 test days, mean daily cost falls by 12.57\% and aggregate normalised constraint violation falls by 88.34\% relative to the naive baseline. To the best of our knowledge, this is the largest grid-edge learning problem reported in the literature in terms of the number of agents trained and the size of the power network. Figure~\ref{fig:cs4-million-dispatch} (Appendix~\ref{app:additional-figures}) shows the dispatch of the trained policies.

\Needspace{12\baselineskip}
\section{Conclusion}

SAGEflex supports scalable grid-edge coordination across three spatial scales, from individual sites to national transmission networks. SAGEflex compiles agent learning and power network simulation
together on GPUs and exploits sparsity in both AC power flow and its implicit differentiation. 

With these features, SAGEflex trains 1,020,000 agents without parameter sharing on a 1,024,206-node network in 1.82 hours using four GH200 GPUs (400 updates, 614,400 environment steps). Across 31 test days, mean daily cost and aggregate normalised constraint violation fall by 12.57\% and 88.34\%, respectively, relative to the naive baseline. To the best of our knowledge, this is the largest grid-edge
learning problem demonstrated to date, with $85{,}000\times$ as many agents per environment as the PowerZooJax experiment~\citep{pan2026powerzoojax}.

Future extensions will address changing network topologies, coordination across multiple time scales and participation in electricity markets under real-world market rules.

\Needspace{6\baselineskip}
\section*{Acknowledgment}

This work was supported by the ARIA Safeguarded AI Programme and the EPSRC (award ref. EP/Z536283/1).

\section*{Impact Statement}

SAGEflex facilitates research into coordinating millions of
flexible grid-edge devices to accommodate renewable generation, reduce
electricity bills and defer expensive network reinforcement. The JAX-native backend supports accelerated simulation accross hardware families, including CPU, NVIDIA and AMD GPUs, TPUs, and beyond. Practical
deployment should consider grid reliability, consumer privacy
and the equitable distribution of benefits among consumers.

\section*{AI Disclosure Statement}

We used generative AI tools to assist with software development,
experimental execution, literature
search, figure preparation and manuscript proofreading. We evaluated
the implementations through numerical tests and comparisons
with established solvers. We are deeply involved in the overall design and inspection at all stages. The authors take full responsibility
for the content of this paper.

\bibliographystyle{icml2027}
\bibliography{references}

\appendix
\onecolumn
\setlength{\LTcapwidth}{\linewidth}
\section{AC power flow benchmarks}
\label{app:complete-results}
Tables~\ref{app:cs2-distribution-times} and~\ref{app:cs2-transmission-times} give the full results for Section~\ref{sec:cs2}.
We use OpenDSS as the reference solver for distribution networks and Numba-accelerated pandapower for transmission networks.
For each network, all solvers use the same load multipliers uniformly sampled in $[0.8,1.2]$ for each node load in each scenario of the batch.
The network size $N$ counts nodes for distribution and buses for transmission.
A batch contains $B=1$ or $100$ instances of the same network.
Each of the $W$ persistent OpenDSS or pandapower workers solves one instance at a time on one thread. We divide the median batch time by $B$ to obtain the time per instance.

We benchmarked the direct GPU solvers and gpusim2grid on the same GPU, varying their execution order and synchronising each call. We report the median of 30 timed calls after six warmups
(five timed calls after one warmup for CPU solvers, dense Z and GMRES). Certain rows of the table are observed to have great timing variance, so we increased the number of timed calls to 90 for one of them and 150 for 79 of 288 rows for all solvers.

% For one batch with timing deviations above 30\% from an earlier run, we performed additional runs to increase the 30 timed calls to 90. Then, for the 79 of 288 JAX-native GPU timings that still differed by more than 5\% from the earlier run, we increased the number of time calls further to 150.

All transmission solvers start from the same specified voltages and include the first Newton factorisation in the measurement.
For each transmission network, batch and gpusim2grid backend, we first count Newton iterations in continuous mode. We then time their faster chunked mode with the largest count in the batch, or 100 iterations if any instance fails to converge. We compare the results of their faster mode, which means they have information advantage in knowing the maximal number of iterations in advance.

The CPU reference times include dispatch to the workers and the return of voltages. GPU timings exclude compilation and input transfers.
% The tables use the reference time with 100 workers for both batch sizes. Section~\ref{sec:cs2} uses one worker at $B=1$ and 100 workers at $B=100$.
We report a speedup only when both solvers converge on the full batch and we can match their results.
The maximum absolute complex voltage differences between our JAX-native GPU solver and the reference CPU solvers (pandapower and OpenDSS) were \(8.26\times10^{-12}\) p.u. for transmission networks and \(2.63\times10^{-8}\) p.u. for distribution networks.
% An instance counts as converged if it converges in every timed run. A dash means that a comparison or measurement is unavailable.

On distribution networks, one can either use the original Z-Bus method by forming the dense buse impedance matrix on the GPU (SAGEflex native Z). This avoids solving the sparse linear system but performs sandard dense matrix vector production that can create memory issue for large network (and we did not test the dense Z-bus method when the matrics exceed the 32\,GiB memory budget). A smarter approach would be using the sparse bus admittance matrix (impY) that solves a sparse linear system per iteration. Because the admittance matrix is fixed, the factors can be re-used to further accelerate the solution.

For transmission networks, we also tested a JAX-native iterative GPU solver that uses GMRES at each Newton iteration. GMRES is a Krylov method that solves linear systems iteratively using matrix--vector products. In our tests, this approach was slower than the sparse direct solver and did not always converge. On ACTIVSg25k, only $B=1$ finished within two hours. For ACTIVSg70k, the three dense preconditioner blocks alone require 98.82\,GiB.
% The native direct solvers use the same JAX sparse LU factorisation on CPU and GPU.
% For the native direct CPU and KLU solvers, the runtime schedules threads across 80 available logical CPUs.

\begingroup
\setlength{\tabcolsep}{2.2pt}
\renewcommand{\arraystretch}{1.08}
\small
\begin{longtable}{@{}p{.18\linewidth}rrp{.33\linewidth}rrr@{}}
\caption{Distribution power flow time per instance. Speedups are relative to OpenDSS with 100 workers. The last column shows how many of the $B$ instances converged. The benchmarks used an NVIDIA RTX PRO 5000 Blackwell GPU and an AMD EPYC 7453 CPU.}\label{app:cs2-distribution-times}\\
\toprule
Network & $N$ & $B$ & Solver & ms/instance & Speedup ($\times$) & Converged \\
\midrule
\endfirsthead
\multicolumn{7}{l}{\textit{Table~\ref{app:cs2-distribution-times} continued: distribution, OpenDSS comparison}}\\
\toprule
Network & $N$ & $B$ & Solver & ms/instance & Speedup ($\times$) & Converged \\
\midrule
\endhead
\midrule\multicolumn{7}{r}{\textit{Continued on next page}}\\
\endfoot
\bottomrule
\endlastfoot
bmatrixVal & 6 & 1 & OpenDSS, $W=1$ & 0.29668 & 2.39 & 1/1 \\*
 &  &  & OpenDSS, $W=100$ & 0.7076 & 1.00 & 1/1 \\*
 &  &  & SAGEflex native direct GPU (impY) & 0.52353 & 1.35 & 1/1 \\*
 &  &  & SAGEflex cuDSS GPU (impY) & 0.7795 & 0.91 & 1/1 \\*
 &  &  & SAGEflex native Z GPU & 0.36018 & 1.96 & 1/1 \\*
 &  &  & SAGEflex KLU direct CPU (impY) & 0.12995 & 5.45 & 1/1 \\*
 &  &  & SAGEflex native direct CPU (impY) & 0.1494 & 4.74 & 1/1 \\
\addlinespace[1pt]
bmatrixVal & 6 & 100 & OpenDSS, $W=1$ & 0.018834 & 2.10 & 100/100 \\
\end{longtable}
\endgroup

\begingroup
\setlength{\tabcolsep}{2.2pt}
\renewcommand{\arraystretch}{1.08}
\small
\begin{longtable}{@{}p{.225\linewidth}rrp{.245\linewidth}rrr@{}}
\caption{Transmission power flow time per instance. Speedups are relative to the pandapower Newton solver with 100 workers. The last column shows how many of the $B$ instances converged. The benchmarks used an NVIDIA RTX PRO 5000 Blackwell GPU and an AMD EPYC 7453 CPU.}\label{app:cs2-transmission-times}\\
\toprule
Network & $N$ & $B$ & Solver & ms/instance & Speedup ($\times$) & Converged \\
\midrule
\endfirsthead
\multicolumn{7}{l}{\textit{Table~\ref{app:cs2-transmission-times} continued: transmission, pandapower comparison}}\\
\toprule
Network & $N$ & $B$ & Solver & ms/instance & Speedup ($\times$) & Converged \\
\midrule
\endhead
\midrule\multicolumn{7}{r}{\textit{Continued on next page}}\\
\endfoot
\bottomrule
\endlastfoot
case4gs & 4 & 1 & pandapower, $W=1$ & 2.8137 & 1.12 & 1/1 \\*
 &  &  & pandapower, $W=100$ & 3.1441 & 1.00 & 1/1 \\*
 &  &  & SAGEflex native direct GPU & 0.86886 & 3.62 & 1/1 \\*
 &  &  & SAGEflex cuDSS GPU & 0.82974 & 3.79 & 1/1 \\*
 &  &  & gpusim2grid cuDSS & 0.72157 & 4.36 & 1/1 \\*
 &  &  & gpusim2grid own\_lu & 0.73785 & 4.26 & 1/1 \\*
 &  &  & SAGEflex native indirect GPU & 2.2281 & 1.41 & 1/1 \\*
 &  &  & SAGEflex KLU direct CPU & 0.11814 & 26.61 & 1/1 \\
\end{longtable}
\endgroup

\clearpage
\section{Power flow and implicit load gradients}
\label{app:joint-direct}
Section~\ref{sec:learning} measures how much time it takes to compute a load gradient in addition to solving the power flow.
Tables~\ref{app:joint-distribution-time} and~\ref{app:joint-transmission-time} give the time for both operations together.
Tables~\ref{app:joint-distribution-accuracy} and~\ref{app:joint-transmission-accuracy} compare each solver with finite differences from OpenDSS and pandapower, respectively.

We time the JAX-native solver on GPU and CPU, cuDSS on GPU and KLU on CPU. Each instance starts from its specified voltage, and all distribution solvers use impY, a method that implicitly solve sparse linear systems using the bus admittance matrix without forming the dense impedance matrix in the Zbus algorithm.
We use the same timing protocol as for forward power flow. The distribution solvers reuse the factors of the fixed admittance matrix.
Each run ends when the power flow outputs, objective and gradient are ready. We divide the median time by $B$.

To validate the correctness of our implicit AC power flow differentiation, we check the directional derivatives of the objective $L$, and compare it against finite difference. 
\[
L=\frac{P_{\rm slack}}{S_{\rm scale}}
  +\frac{0.1}{|\mathcal E|}\sum_{j\in\mathcal E}|V_j|_{\rm pu},
\]
where $P_{\rm slack}$ is the net active power injected at the slack nodes in kW,
and $\mathcal E$ contains the energised nodes.
The fixed scale $S_{\rm scale}$ is the sum of nominal apparent load magnitudes
in kVA for distribution, or nominal active load magnitudes in kW for transmission,
with respective minima of $1\,\mathrm{kVA}$ and $1\,\mathrm{kW}$.
For each of the $n_L$ nonzero loads, let $P_i^0$ and $Q_i^0$ denote the active and reactive demand in the sampled scenario. We scale both by $\alpha_i$ and evaluate the gradient at $\alpha_i=1$ for all loads.
\[
P_i=\alpha_i P_i^0,\qquad
Q_i=\alpha_i Q_i^0,\qquad
g_i=\frac{\partial L}{\partial\alpha_i},\quad i=1,\ldots,n_L.
\]
To compute the centred finite difference of $L$, we solve the power flow at positive and negative load perturbations using OpenDSS for distribution networks and pandapower for transmission networks.
We compare the implicit directional derivative $\boldsymbol{g}^{\top}\boldsymbol{d}$ from each sparse solver in SAGEflex with this finite difference.
Here $\boldsymbol{g}\in\R^{n_L}$ contains the derivatives $g_i$. We use two directions $\boldsymbol{d}\in\R^{n_L}$: one increases all loads together and the other assigns a fixed random sign to each load.
For a finite difference estimate $D_{\rm FD}$, the normalised difference is $|\boldsymbol{g}^{\top}\boldsymbol{d}-D_{\rm FD}|/\max(1,|D_{\rm FD}|)$. Each table entry gives the maximum over the two directions and the $B$ scenarios for that solver.

We include a check when the original power flows converge, their voltage magnitudes agree within $2\times10^{-5}$ pu, and the implicit solve returns a finite objective and gradient at convergence.
Both perturbed reference solves must also converge.
OpenDSS uses a step of $10^{-3}$. For pandapower, we halve the step from $10^{-3}$ to as little as $1.25\times10^{-4}$ and use Richardson extrapolation when successive estimates agree within $2\times10^{-4}\max(1,|D_h|)$, where $D_h$ is the estimate at the smaller step. We omit the check if they do not agree.

The bmatrixVal network has no nonzero loads. We time derivatives with respect to active and reactive power at each rated node and omit the load multiplier check.
At $B=100$, we omit the cuDSS gradient for \texttt{ieee8500\_multi\_100} because it exceeded GPU memory in the earlier benchmark. KLU reported a nonfinite matrix for \texttt{case145} at this batch size.
Across all networks and solvers, the largest normalised difference was $2.01\times10^{-5}$.

\begingroup
\small
\setlength{\tabcolsep}{3pt}
\renewcommand{\arraystretch}{1.06}
\begin{longtable}{@{}lrrrrrr@{}}
\caption{Time to solve distribution power flow and compute the AC load flow gradient, in milliseconds per instance. The benchmarks used an NVIDIA RTX PRO 5000 Blackwell GPU and an AMD EPYC 7453 CPU.}\label{app:joint-distribution-time}\\
\toprule
Case & $N$ & $B$ & impY native GPU & impY cuDSS GPU & impY native CPU & impY KLU CPU \\
\midrule\endfirsthead
\multicolumn{7}{l}{\textit{Table~\ref{app:joint-distribution-time} continued: forward + reverse time (ms/instance)}}\\
\toprule
Case & $N$ & $B$ & impY native GPU & impY cuDSS GPU & impY native CPU & impY KLU CPU \\
\midrule\endhead
\bottomrule\endfoot
bmatrixVal & 6 & 1 & $0.474$ & $0.7687$ & $0.3948$ & $0.2055$ \\*
 &  & 100 & $0.005433$ & $0.008792$ & $0.01501$ & $0.01145$ \\
4Bus-DY-Bal & 9 & 1 & $0.7038$ & $1.328$ & $0.3681$ & $0.224$ \\*
 &  & 100 & $0.00867$ & $0.01794$ & $0.01532$ & $0.02946$ \\
4Bus-YY-Bal & 9 & 1 & $0.7078$ & $1.349$ & $0.3063$ & $0.2521$ \\*
 &  & 100 & $0.009482$ & $0.0193$ & $0.01528$ & $0.02638$ \\
4Bus-YY-Bal-xfmr & 9 & 1 & $0.7347$ & $1.457$ & $0.4029$ & $0.1686$ \\*
 &  & 100 & $0.009658$ & $0.01991$ & $0.02272$ & $0.02783$ \\
ieee13 & 36 & 1 & $0.8316$ & $1.559$ & $1.017$ & $0.184$ \\*
 &  & 100 & $0.01596$ & $0.02233$ & $0.07199$ & $0.05977$ \\
13BusOxEmf & 39 & 1 & $0.8867$ & $1.574$ & $1.205$ & $0.398$ \\*
 &  & 100 & $0.01599$ & $0.0229$ & $0.09874$ & $0.08941$ \\
13BusXfmr & 45 & 1 & $0.8762$ & $1.706$ & $2.079$ & $0.4162$ \\*
 &  & 100 & $0.0163$ & $0.02287$ & $0.189$ & $0.08112$ \\
ieee123 & 375 & 1 & $2.099$ & $2.626$ & $2.4$ & $2.185$ \\*
 &  & 100 & $0.03554$ & $0.04267$ & $0.9024$ & $0.3997$ \\
eulv\_reduced & 378 & 1 & $1.476$ & $1.751$ & $3.116$ & $2.442$ \\*
 &  & 100 & $0.02549$ & $0.03105$ & $1.093$ & $0.3633$ \\
n5\_1 & 393 & 1 & $1.051$ & $1.378$ & $3.729$ & $2.084$ \\*
 &  & 100 & $0.02034$ & $0.02814$ & $0.8172$ & $0.3223$ \\
n5\_2 & 582 & 1 & $1.213$ & $1.605$ & $3.528$ & $2.357$ \\*
 &  & 100 & $0.02568$ & $0.03327$ & $1.286$ & $0.501$ \\
n4\_3 & 795 & 1 & $1.358$ & $1.608$ & $5.471$ & $2.968$ \\*
 &  & 100 & $0.03063$ & $0.03691$ & $1.521$ & $0.6668$ \\
n2\_5 & 927 & 1 & $1.226$ & $1.701$ & $5.478$ & $2.29$ \\*
 &  & 100 & $0.02941$ & $0.04807$ & $1.547$ & $0.6714$ \\
n5\_7 & 960 & 1 & $1.314$ & $1.88$ & $5.899$ & $1.928$ \\*
 &  & 100 & $0.02942$ & $0.0522$ & $1.946$ & $0.7818$ \\
n3\_5 & 1,020 & 1 & $1.531$ & $1.738$ & $8.421$ & $2.904$ \\*
 &  & 100 & $0.0344$ & $0.04362$ & $1.9$ & $0.9014$ \\
n5\_6 & 1,044 & 1 & $1.496$ & $1.699$ & $7.012$ & $3.025$ \\*
 &  & 100 & $0.03506$ & $0.04892$ & $1.894$ & $0.9232$ \\
n4\_1 & 1,125 & 1 & $1.575$ & $1.86$ & $4.079$ & $4.154$ \\*
 &  & 100 & $0.03274$ & $0.04424$ & $1.946$ & $1.035$ \\
n10\_1 & 1,149 & 1 & $1.491$ & $1.622$ & $7.974$ & $2.999$ \\*
 &  & 100 & $0.03405$ & $0.04014$ & $1.991$ & $1.148$ \\
n4\_2 & 1,176 & 1 & $1.464$ & $1.892$ & $6.467$ & $2.362$ \\*
 &  & 100 & $0.03839$ & $0.04738$ & $2.257$ & $1.141$ \\
n4\_6 & 1,197 & 1 & $1.632$ & $1.956$ & $4.927$ & $4.664$ \\*
 &  & 100 & $0.04229$ & $0.04931$ & $2.441$ & $1.165$ \\
n10\_3 & 1,206 & 1 & $1.465$ & $1.814$ & $5.832$ & $3.994$ \\*
 &  & 100 & $0.03716$ & $0.04608$ & $2.632$ & $1.135$ \\
n4\_5 & 1,221 & 1 & $1.422$ & $1.676$ & $8.861$ & $4.408$ \\*
 &  & 100 & $0.03572$ & $0.04574$ & $2.231$ & $1.088$ \\
n10\_5 & 1,353 & 1 & $1.681$ & $2.082$ & $9.489$ & $4.073$ \\*
 &  & 100 & $0.03799$ & $0.05454$ & $2.737$ & $1.216$ \\
n10\_2 & 1,371 & 1 & $1.529$ & $1.769$ & $8.635$ & $4.466$ \\*
 &  & 100 & $0.03396$ & $0.04635$ & $2.694$ & $1.281$ \\
n5\_4 & 1,374 & 1 & $1.678$ & $2.112$ & $9.138$ & $3.689$ \\*
 &  & 100 & $0.04321$ & $0.05791$ & $2.622$ & $1.402$ \\
n10\_6 & 1,389 & 1 & $1.308$ & $1.64$ & $8.132$ & $4.313$ \\*
 &  & 100 & $0.03446$ & $0.05057$ & $2.39$ & $0.9975$ \\
n5\_8 & 1,407 & 1 & $1.8$ & $2.251$ & $6.745$ & $3.93$ \\*
 &  & 100 & $0.03992$ & $0.05988$ & $2.818$ & $1.303$ \\
n1\_3 & 1,515 & 1 & $1.92$ & $2.4$ & $11.16$ & $3.782$ \\*
 &  & 100 & $0.04681$ & $0.07113$ & $3.26$ & $1.433$ \\
n1\_2 & 1,518 & 1 & $1.731$ & $2.146$ & $11.19$ & $4.64$ \\*
 &  & 100 & $0.0438$ & $0.07332$ & $3.021$ & $1.424$ \\
n10\_4 & 1,755 & 1 & $1.518$ & $1.709$ & $13.07$ & $3.801$ \\*
 &  & 100 & $0.04198$ & $0.05606$ & $3.532$ & $1.675$ \\
n3\_4 & 1,827 & 1 & $1.949$ & $2.24$ & $17.58$ & $6.785$ \\*
 &  & 100 & $0.05638$ & $0.06915$ & $3.948$ & $2.044$ \\
n3\_6 & 1,920 & 1 & $1.717$ & $2.257$ & $15.97$ & $3.122$ \\*
 &  & 100 & $0.05588$ & $0.07788$ & $5.034$ & $2.134$ \\
eulv & 2,721 & 1 & $2.006$ & $2.563$ & $21.59$ & $8.483$ \\*
 &  & 100 & $0.07298$ & $0.1002$ & $5.554$ & $3.389$ \\
n1\_1 & 2,721 & 1 & $1.951$ & $2.4$ & $20.38$ & $9.556$ \\*
 &  & 100 & $0.07263$ & $0.1003$ & $5.391$ & $3.593$ \\
n3\_2 & 3,048 & 1 & $1.995$ & $2.554$ & $20.57$ & $10.08$ \\*
 &  & 100 & $0.0822$ & $0.1101$ & $5.263$ & $3.663$ \\
n5\_5 & 3,522 & 1 & $2.492$ & $3.047$ & $29.01$ & $12.81$ \\*
 &  & 100 & $0.09343$ & $0.1299$ & $7.843$ & $4.4$ \\
n1\_4 & 3,693 & 1 & $2.587$ & $3.214$ & $36.13$ & $8.165$ \\*
 &  & 100 & $0.0982$ & $0.1454$ & $7.191$ & $4.361$ \\
n3\_3 & 3,771 & 1 & $2.271$ & $2.857$ & $36.83$ & $13.29$ \\*
 &  & 100 & $0.1033$ & $0.1394$ & $7.812$ & $5.101$ \\
n4\_4 & 3,873 & 1 & $2.328$ & $2.781$ & $24.89$ & $7.103$ \\*
 &  & 100 & $0.09662$ & $0.1343$ & $6.747$ & $4.429$ \\
n3\_1 & 3,912 & 1 & $2.681$ & $3.281$ & $35.42$ & $14.59$ \\*
 &  & 100 & $0.1066$ & $0.1366$ & $8.01$ & $4.807$ \\
n2\_4 & 4,815 & 1 & $2.684$ & $3.227$ & $44.4$ & $9.289$ \\*
 &  & 100 & $0.1397$ & $0.2735$ & $10.11$ & $6.03$ \\
n2\_3 & 5,043 & 1 & $1.889$ & $2.358$ & $37.09$ & $11.65$ \\*
 &  & 100 & $0.122$ & $0.2212$ & $9.775$ & $5.906$ \\
n2\_2 & 6,762 & 1 & $2.507$ & $2.897$ & $51.08$ & $19.57$ \\*
 &  & 100 & $0.1823$ & $0.2691$ & $12.54$ & $8.894$ \\
n2\_1 & 6,861 & 1 & $2.179$ & $2.66$ & $53.37$ & $26.14$ \\*
 &  & 100 & $0.1626$ & $0.2965$ & $12.06$ & $8.147$ \\
ieee8500 & 8,538 & 1 & $2.075$ & $2.521$ & $65.23$ & $14.8$ \\*
 &  & 100 & $0.1585$ & $0.2648$ & $9.653$ & $7.864$ \\
n5\_3 & 8,709 & 1 & $2.666$ & $3.079$ & $65.31$ & $39.15$ \\*
 &  & 100 & $0.2737$ & $0.3993$ & $19.49$ & $12.86$ \\
ieee8500\_multi\_10 & 85,353 & 1 & $5.371$ & $5.6$ & $150.7$ & $222.6$ \\*
 &  & 100 & $1.391$ & $2.529$ & $113.7$ & $66.88$ \\
ieee8500\_multi\_100 & 853,503 & 1 & $16.84$ & $39.58$ & $1031$ & $1706$ \\*
 &  & 100 & $14.65$ & -- & $942.6$ & $853.7$ \\
\end{longtable}
\endgroup

\begingroup
\small
\setlength{\tabcolsep}{3pt}
\renewcommand{\arraystretch}{1.06}
\begin{longtable}{@{}lrrrrr@{}}
\caption{Maximum normalised difference between the implicit directional derivative from each solver and the finite difference from OpenDSS on distribution networks. The benchmarks used an NVIDIA RTX PRO 5000 Blackwell GPU and an AMD EPYC 7453 CPU.}\label{app:joint-distribution-accuracy}\\
\toprule
Case & $B$ & JAX native GPU & JAX native CPU & cuDSS GPU & KLU CPU \\
\midrule\endfirsthead
\multicolumn{6}{l}{\textit{Table~\ref{app:joint-distribution-accuracy} continued: distribution gradient error}}\\
\toprule
Case & $B$ & JAX native GPU & JAX native CPU & cuDSS GPU & KLU CPU \\
\midrule\endhead
\bottomrule\endfoot
bmatrixVal & 1 & -- & -- & -- & -- \\*
 & 100 & -- & -- & -- & -- \\
4Bus-DY-Bal & 1 & $4.97{\times}10^{-9}$ & $4.97{\times}10^{-9}$ & $4.97{\times}10^{-9}$ & $4.97{\times}10^{-9}$ \\*
 & 100 & $2.83{\times}10^{-8}$ & $2.83{\times}10^{-8}$ & $2.83{\times}10^{-8}$ & $2.83{\times}10^{-8}$ \\
4Bus-YY-Bal & 1 & $3.92{\times}10^{-8}$ & $3.92{\times}10^{-8}$ & $3.92{\times}10^{-8}$ & $3.92{\times}10^{-8}$ \\*
 & 100 & $4.45{\times}10^{-8}$ & $4.45{\times}10^{-8}$ & $4.45{\times}10^{-8}$ & $4.45{\times}10^{-8}$ \\
4Bus-YY-Bal-xfmr & 1 & $3.52{\times}10^{-8}$ & $3.52{\times}10^{-8}$ & $3.52{\times}10^{-8}$ & $3.52{\times}10^{-8}$ \\*
 & 100 & $5.45{\times}10^{-8}$ & $5.45{\times}10^{-8}$ & $5.45{\times}10^{-8}$ & $5.45{\times}10^{-8}$ \\
ieee13 & 1 & $2.75{\times}10^{-8}$ & $2.75{\times}10^{-8}$ & $2.75{\times}10^{-8}$ & $2.53{\times}10^{-8}$ \\*
 & 100 & $5.36{\times}10^{-8}$ & $5.36{\times}10^{-8}$ & $5.36{\times}10^{-8}$ & $5.55{\times}10^{-8}$ \\
13BusOxEmf & 1 & $1.45{\times}10^{-8}$ & $1.45{\times}10^{-8}$ & $1.45{\times}10^{-8}$ & $1.45{\times}10^{-8}$ \\*
 & 100 & $1.92{\times}10^{-8}$ & $1.92{\times}10^{-8}$ & $1.92{\times}10^{-8}$ & $1.92{\times}10^{-8}$ \\
13BusXfmr & 1 & $1.51{\times}10^{-8}$ & $1.51{\times}10^{-8}$ & $1.51{\times}10^{-8}$ & $1.51{\times}10^{-8}$ \\*
 & 100 & $1.85{\times}10^{-8}$ & $1.85{\times}10^{-8}$ & $1.85{\times}10^{-8}$ & $1.85{\times}10^{-8}$ \\
ieee123 & 1 & $6.25{\times}10^{-7}$ & $6.25{\times}10^{-7}$ & $6.25{\times}10^{-7}$ & $6.25{\times}10^{-7}$ \\*
 & 100 & $7.22{\times}10^{-7}$ & $7.22{\times}10^{-7}$ & $7.22{\times}10^{-7}$ & $7.22{\times}10^{-7}$ \\
eulv\_reduced & 1 & $7.73{\times}10^{-8}$ & $7.73{\times}10^{-8}$ & $7.73{\times}10^{-8}$ & $7.73{\times}10^{-8}$ \\*
 & 100 & $7.86{\times}10^{-8}$ & $7.86{\times}10^{-8}$ & $7.86{\times}10^{-8}$ & $7.86{\times}10^{-8}$ \\
n5\_1 & 1 & $1.07{\times}10^{-8}$ & $1.07{\times}10^{-8}$ & $1.07{\times}10^{-8}$ & $1.07{\times}10^{-8}$ \\*
 & 100 & $1.52{\times}10^{-8}$ & $1.52{\times}10^{-8}$ & $1.52{\times}10^{-8}$ & $1.52{\times}10^{-8}$ \\
n5\_2 & 1 & $1.05{\times}10^{-8}$ & $1.05{\times}10^{-8}$ & $1.05{\times}10^{-8}$ & $1.05{\times}10^{-8}$ \\*
 & 100 & $3.68{\times}10^{-8}$ & $3.68{\times}10^{-8}$ & $3.68{\times}10^{-8}$ & $3.68{\times}10^{-8}$ \\
n4\_3 & 1 & $6.75{\times}10^{-9}$ & $6.75{\times}10^{-9}$ & $6.75{\times}10^{-9}$ & $6.75{\times}10^{-9}$ \\*
 & 100 & $7.30{\times}10^{-9}$ & $7.30{\times}10^{-9}$ & $7.30{\times}10^{-9}$ & $7.30{\times}10^{-9}$ \\
n2\_5 & 1 & $4.77{\times}10^{-8}$ & $4.77{\times}10^{-8}$ & $4.77{\times}10^{-8}$ & $4.77{\times}10^{-8}$ \\*
 & 100 & $5.04{\times}10^{-8}$ & $5.04{\times}10^{-8}$ & $5.04{\times}10^{-8}$ & $5.04{\times}10^{-8}$ \\
n5\_7 & 1 & $4.77{\times}10^{-8}$ & $4.77{\times}10^{-8}$ & $4.77{\times}10^{-8}$ & $4.77{\times}10^{-8}$ \\*
 & 100 & $5.02{\times}10^{-8}$ & $5.02{\times}10^{-8}$ & $5.02{\times}10^{-8}$ & $5.02{\times}10^{-8}$ \\
n3\_5 & 1 & $2.17{\times}10^{-8}$ & $2.17{\times}10^{-8}$ & $2.17{\times}10^{-8}$ & $2.17{\times}10^{-8}$ \\*
 & 100 & $2.29{\times}10^{-8}$ & $2.29{\times}10^{-8}$ & $2.29{\times}10^{-8}$ & $2.29{\times}10^{-8}$ \\
n5\_6 & 1 & $7.02{\times}10^{-9}$ & $7.02{\times}10^{-9}$ & $7.02{\times}10^{-9}$ & $7.02{\times}10^{-9}$ \\*
 & 100 & $3.20{\times}10^{-8}$ & $3.20{\times}10^{-8}$ & $3.20{\times}10^{-8}$ & $3.20{\times}10^{-8}$ \\
n4\_1 & 1 & $1.19{\times}10^{-8}$ & $1.19{\times}10^{-8}$ & $1.19{\times}10^{-8}$ & $1.19{\times}10^{-8}$ \\*
 & 100 & $2.19{\times}10^{-8}$ & $2.19{\times}10^{-8}$ & $2.19{\times}10^{-8}$ & $2.19{\times}10^{-8}$ \\
n10\_1 & 1 & $2.18{\times}10^{-8}$ & $2.18{\times}10^{-8}$ & $2.18{\times}10^{-8}$ & $2.18{\times}10^{-8}$ \\*
 & 100 & $2.30{\times}10^{-8}$ & $2.30{\times}10^{-8}$ & $2.30{\times}10^{-8}$ & $2.30{\times}10^{-8}$ \\
n4\_2 & 1 & $1.25{\times}10^{-8}$ & $1.25{\times}10^{-8}$ & $1.25{\times}10^{-8}$ & $1.25{\times}10^{-8}$ \\*
 & 100 & $2.10{\times}10^{-8}$ & $2.10{\times}10^{-8}$ & $2.10{\times}10^{-8}$ & $2.10{\times}10^{-8}$ \\
n4\_6 & 1 & $3.13{\times}10^{-8}$ & $3.13{\times}10^{-8}$ & $3.13{\times}10^{-8}$ & $3.13{\times}10^{-8}$ \\*
 & 100 & $3.25{\times}10^{-8}$ & $3.25{\times}10^{-8}$ & $3.25{\times}10^{-8}$ & $3.25{\times}10^{-8}$ \\
n10\_3 & 1 & $1.22{\times}10^{-8}$ & $1.22{\times}10^{-8}$ & $1.22{\times}10^{-8}$ & $1.22{\times}10^{-8}$ \\*
 & 100 & $4.75{\times}10^{-8}$ & $4.75{\times}10^{-8}$ & $4.75{\times}10^{-8}$ & $4.75{\times}10^{-8}$ \\
n4\_5 & 1 & $1.20{\times}10^{-8}$ & $1.20{\times}10^{-8}$ & $1.20{\times}10^{-8}$ & $1.20{\times}10^{-8}$ \\*
 & 100 & $2.19{\times}10^{-8}$ & $2.19{\times}10^{-8}$ & $2.19{\times}10^{-8}$ & $2.19{\times}10^{-8}$ \\
n10\_5 & 1 & $4.46{\times}10^{-9}$ & $4.46{\times}10^{-9}$ & $4.46{\times}10^{-9}$ & $4.45{\times}10^{-9}$ \\*
 & 100 & $5.08{\times}10^{-9}$ & $5.08{\times}10^{-9}$ & $5.08{\times}10^{-9}$ & $5.08{\times}10^{-9}$ \\
n10\_2 & 1 & $1.12{\times}10^{-8}$ & $1.12{\times}10^{-8}$ & $1.12{\times}10^{-8}$ & $1.12{\times}10^{-8}$ \\*
 & 100 & $1.35{\times}10^{-8}$ & $1.35{\times}10^{-8}$ & $1.35{\times}10^{-8}$ & $1.35{\times}10^{-8}$ \\
n5\_4 & 1 & $1.26{\times}10^{-8}$ & $1.26{\times}10^{-8}$ & $1.26{\times}10^{-8}$ & $1.26{\times}10^{-8}$ \\*
 & 100 & $1.29{\times}10^{-8}$ & $1.29{\times}10^{-8}$ & $1.29{\times}10^{-8}$ & $1.29{\times}10^{-8}$ \\
n10\_6 & 1 & $1.13{\times}10^{-8}$ & $1.14{\times}10^{-8}$ & $1.13{\times}10^{-8}$ & $1.13{\times}10^{-8}$ \\*
 & 100 & $1.33{\times}10^{-8}$ & $1.33{\times}10^{-8}$ & $1.33{\times}10^{-8}$ & $1.33{\times}10^{-8}$ \\
n5\_8 & 1 & $1.45{\times}10^{-8}$ & $1.45{\times}10^{-8}$ & $1.45{\times}10^{-8}$ & $1.45{\times}10^{-8}$ \\*
 & 100 & $1.53{\times}10^{-8}$ & $1.53{\times}10^{-8}$ & $1.53{\times}10^{-8}$ & $1.53{\times}10^{-8}$ \\
n1\_3 & 1 & $1.62{\times}10^{-8}$ & $1.62{\times}10^{-8}$ & $1.62{\times}10^{-8}$ & $1.62{\times}10^{-8}$ \\*
 & 100 & $1.64{\times}10^{-8}$ & $1.64{\times}10^{-8}$ & $1.64{\times}10^{-8}$ & $1.64{\times}10^{-8}$ \\
n1\_2 & 1 & $4.19{\times}10^{-8}$ & $4.19{\times}10^{-8}$ & $4.19{\times}10^{-8}$ & $4.20{\times}10^{-8}$ \\*
 & 100 & $4.82{\times}10^{-8}$ & $4.82{\times}10^{-8}$ & $4.82{\times}10^{-8}$ & $4.82{\times}10^{-8}$ \\
n10\_4 & 1 & $4.65{\times}10^{-8}$ & $4.65{\times}10^{-8}$ & $4.65{\times}10^{-8}$ & $4.65{\times}10^{-8}$ \\*
 & 100 & $5.08{\times}10^{-8}$ & $5.08{\times}10^{-8}$ & $5.08{\times}10^{-8}$ & $5.08{\times}10^{-8}$ \\
n3\_4 & 1 & $1.44{\times}10^{-8}$ & $1.44{\times}10^{-8}$ & $1.44{\times}10^{-8}$ & $1.44{\times}10^{-8}$ \\*
 & 100 & $1.47{\times}10^{-8}$ & $1.47{\times}10^{-8}$ & $1.47{\times}10^{-8}$ & $1.47{\times}10^{-8}$ \\
n3\_6 & 1 & $7.12{\times}10^{-8}$ & $7.12{\times}10^{-8}$ & $7.12{\times}10^{-8}$ & $7.12{\times}10^{-8}$ \\*
 & 100 & $7.32{\times}10^{-8}$ & $7.32{\times}10^{-8}$ & $7.32{\times}10^{-8}$ & $7.32{\times}10^{-8}$ \\
eulv & 1 & $1.60{\times}10^{-8}$ & $1.60{\times}10^{-8}$ & $1.60{\times}10^{-8}$ & $1.60{\times}10^{-8}$ \\*
 & 100 & $1.63{\times}10^{-8}$ & $1.63{\times}10^{-8}$ & $1.63{\times}10^{-8}$ & $1.63{\times}10^{-8}$ \\
n1\_1 & 1 & $1.59{\times}10^{-8}$ & $1.59{\times}10^{-8}$ & $1.59{\times}10^{-8}$ & $1.59{\times}10^{-8}$ \\*
 & 100 & $1.62{\times}10^{-8}$ & $1.62{\times}10^{-8}$ & $1.62{\times}10^{-8}$ & $1.62{\times}10^{-8}$ \\
n3\_2 & 1 & $6.15{\times}10^{-9}$ & $6.15{\times}10^{-9}$ & $6.16{\times}10^{-9}$ & $6.16{\times}10^{-9}$ \\*
 & 100 & $6.26{\times}10^{-9}$ & $6.25{\times}10^{-9}$ & $6.27{\times}10^{-9}$ & $6.26{\times}10^{-9}$ \\
n5\_5 & 1 & $7.45{\times}10^{-8}$ & $7.45{\times}10^{-8}$ & $7.45{\times}10^{-8}$ & $7.45{\times}10^{-8}$ \\*
 & 100 & $7.51{\times}10^{-8}$ & $7.51{\times}10^{-8}$ & $7.51{\times}10^{-8}$ & $7.51{\times}10^{-8}$ \\
n1\_4 & 1 & $1.46{\times}10^{-8}$ & $1.46{\times}10^{-8}$ & $1.46{\times}10^{-8}$ & $1.46{\times}10^{-8}$ \\*
 & 100 & $1.47{\times}10^{-8}$ & $1.47{\times}10^{-8}$ & $1.47{\times}10^{-8}$ & $1.47{\times}10^{-8}$ \\
n3\_3 & 1 & $3.45{\times}10^{-8}$ & $3.45{\times}10^{-8}$ & $3.45{\times}10^{-8}$ & $3.45{\times}10^{-8}$ \\*
 & 100 & $4.41{\times}10^{-8}$ & $4.41{\times}10^{-8}$ & $4.41{\times}10^{-8}$ & $4.41{\times}10^{-8}$ \\
n4\_4 & 1 & $2.20{\times}10^{-8}$ & $2.20{\times}10^{-8}$ & $2.20{\times}10^{-8}$ & $2.20{\times}10^{-8}$ \\*
 & 100 & $2.23{\times}10^{-8}$ & $2.23{\times}10^{-8}$ & $2.23{\times}10^{-8}$ & $2.23{\times}10^{-8}$ \\
n3\_1 & 1 & $1.01{\times}10^{-8}$ & $1.01{\times}10^{-8}$ & $1.01{\times}10^{-8}$ & $1.00{\times}10^{-8}$ \\*
 & 100 & $1.48{\times}10^{-8}$ & $1.48{\times}10^{-8}$ & $1.48{\times}10^{-8}$ & $1.48{\times}10^{-8}$ \\
n2\_4 & 1 & $4.25{\times}10^{-8}$ & $4.25{\times}10^{-8}$ & $4.25{\times}10^{-8}$ & $4.25{\times}10^{-8}$ \\*
 & 100 & $4.42{\times}10^{-8}$ & $4.42{\times}10^{-8}$ & $4.42{\times}10^{-8}$ & $4.42{\times}10^{-8}$ \\
n2\_3 & 1 & $4.62{\times}10^{-8}$ & $4.62{\times}10^{-8}$ & $4.62{\times}10^{-8}$ & $4.62{\times}10^{-8}$ \\*
 & 100 & $4.67{\times}10^{-8}$ & $4.67{\times}10^{-8}$ & $4.67{\times}10^{-8}$ & $4.67{\times}10^{-8}$ \\
n2\_2 & 1 & $6.06{\times}10^{-8}$ & $6.06{\times}10^{-8}$ & $6.06{\times}10^{-8}$ & $6.06{\times}10^{-8}$ \\*
 & 100 & $6.11{\times}10^{-8}$ & $6.11{\times}10^{-8}$ & $6.11{\times}10^{-8}$ & $6.11{\times}10^{-8}$ \\
n2\_1 & 1 & $3.42{\times}10^{-8}$ & $3.42{\times}10^{-8}$ & $3.42{\times}10^{-8}$ & $3.42{\times}10^{-8}$ \\*
 & 100 & $3.43{\times}10^{-8}$ & $3.43{\times}10^{-8}$ & $3.43{\times}10^{-8}$ & $3.43{\times}10^{-8}$ \\
ieee8500 & 1 & $1.57{\times}10^{-8}$ & $1.57{\times}10^{-8}$ & $1.57{\times}10^{-8}$ & $1.57{\times}10^{-8}$ \\*
 & 100 & $1.58{\times}10^{-8}$ & $1.58{\times}10^{-8}$ & $1.58{\times}10^{-8}$ & $1.58{\times}10^{-8}$ \\
n5\_3 & 1 & $9.22{\times}10^{-10}$ & $9.22{\times}10^{-10}$ & $9.27{\times}10^{-10}$ & $9.25{\times}10^{-10}$ \\*
 & 100 & $1.68{\times}10^{-9}$ & $1.68{\times}10^{-9}$ & $1.73{\times}10^{-9}$ & $1.72{\times}10^{-9}$ \\
ieee8500\_multi\_10 & 1 & $1.58{\times}10^{-8}$ & $1.58{\times}10^{-8}$ & $1.58{\times}10^{-8}$ & $1.58{\times}10^{-8}$ \\*
 & 100 & $1.60{\times}10^{-8}$ & $1.60{\times}10^{-8}$ & $1.60{\times}10^{-8}$ & $1.59{\times}10^{-8}$ \\
ieee8500\_multi\_100 & 1 & $4.56{\times}10^{-9}$ & $4.56{\times}10^{-9}$ & $4.57{\times}10^{-9}$ & $4.58{\times}10^{-9}$ \\*
 & 100 & $4.68{\times}10^{-9}$ & $4.68{\times}10^{-9}$ & -- & $4.79{\times}10^{-9}$ \\
\end{longtable}
\endgroup

\begingroup
\small
\setlength{\tabcolsep}{3pt}
\renewcommand{\arraystretch}{1.06}
\begin{longtable}{@{}lrrrrrr@{}}
\caption{Time to solve transmission power flow and compute the load gradient, in milliseconds per instance. A subscript shows how many instances passed the accuracy checks. The benchmarks used an NVIDIA RTX PRO 5000 Blackwell GPU and an AMD EPYC 7453 CPU.}\label{app:joint-transmission-time}\\
\toprule
Case & $N$ & $B$ & Native GPU & cuDSS GPU & Native CPU & KLU CPU \\
\midrule\endfirsthead
\multicolumn{7}{l}{\textit{Table~\ref{app:joint-transmission-time} continued: forward + reverse time (ms/instance)}}\\
\toprule
Case & $N$ & $B$ & Native GPU & cuDSS GPU & Native CPU & KLU CPU \\
\midrule\endhead
\bottomrule\endfoot
case4gs & 4 & 1 & $0.7074$ & $1.006$ & $0.1504$ & $0.08389$ \\*
 &  & 100 & $0.00666$ & $0.01085$ & $0.007422$ & $0.004395$ \\
case5 & 5 & 1 & $0.6374$ & $1.026$ & $0.1573$ & $0.1438$ \\*
 &  & 100 & $0.007543$ & $0.01153$ & $0.004615$ & $0.005768$ \\
case6ww & 6 & 1 & $0.7073$ & $1.057$ & $0.2434$ & $0.1738$ \\*
 &  & 100 & $0.006626$ & $0.01126$ & $0.007667$ & $0.009502$ \\
case9 & 9 & 1 & $0.8319$ & $1.198$ & $0.1525$ & $0.2015$ \\*
 &  & 100 & $0.008455$ & $0.01538$ & $0.01578$ & $0.02699$ \\
create\_cigre\_network\_hv & 13 & 1 & $1.091$ & $1.614$ & $0.1724$ & $0.2335$ \\*
 &  & 100 & $0.01457$ & $0.02312$ & $0.05563$ & $0.04994$ \\
case14 & 14 & 1 & $0.8866$ & $1.268$ & $0.1941$ & $0.1302$ \\*
 &  & 100 & $0.01175$ & $0.01686$ & $0.06515$ & $0.0359$ \\
case24\_ieee\_rts & 24 & 1 & $1.061$ & $1.423$ & $0.2213$ & $0.1876$ \\*
 &  & 100 & $0.01401$ & $0.01835$ & $0.05534$ & $0.04908$ \\
GBreducednetwork & 29 & 1 & $1.096$ & $1.413$ & $0.2594$ & $0.164$ \\*
 &  & 100 & $0.01315$ & $0.01804$ & $0.05352$ & $0.04401$ \\
case30 & 30 & 1 & $1.07$ & $1.272$ & $0.248$ & $0.1811$ \\*
 &  & 100 & $0.01125$ & $0.01539$ & $0.1193$ & $0.04275$ \\
case\_ieee30 & 30 & 1 & $1.196$ & $1.389$ & $0.2569$ & $0.3518$ \\*
 &  & 100 & $0.01298$ & $0.01914$ & $0.1014$ & $0.05314$ \\
case33bw & 33 & 1 & $1.19$ & $1.322$ & $0.3203$ & $0.1903$ \\*
 &  & 100 & $0.01184$ & $0.01763$ & $0.1781$ & $0.05893$ \\
case39 & 39 & 1 & $1.187$ & $1.423$ & $0.3838$ & $0.3776$ \\*
 &  & 100 & $0.01449$ & $0.01924$ & $0.1913$ & $0.07972$ \\
case57 & 57 & 1 & $1.383$ & $1.896$ & $0.5581$ & $0.2569$ \\*
 &  & 100 & $0.01698$ & $0.02436$ & $0.2943$ & $0.1162$ \\
case89pegase & 89 & 1 & $1.625$ & $2.05$ & $0.8397$ & $0.4654$ \\*
 &  & 100 & $0.02196$ & $0.0321$ & $0.5179$ & $0.2061$ \\
case118 & 118 & 1 & $1.338$ & $1.524$ & $0.635$ & $0.3219$ \\*
 &  & 100 & $0.01649$ & $0.02355$ & $0.3395$ & $0.1406$ \\
case145 & 145 & 1 & ${25.98}_{0/1}$ & ${25.16}_{0/1}$ & ${10.32}_{0/1}$ & ${16.73}_{0/1}$ \\*
 &  & 100 & ${0.402}_{44/100}$ & ${0.4704}_{44/100}$ & ${18.53}_{44/100}$ & -- \\
iceland & 189 & 1 & $1.497$ & $1.603$ & $0.8256$ & $0.3233$ \\*
 &  & 100 & $0.02214$ & $0.03186$ & $0.6442$ & $0.3599$ \\
case\_illinois200 & 200 & 1 & $1.689$ & $2.205$ & $1.096$ & $0.3578$ \\*
 &  & 100 & $0.02665$ & $0.04024$ & $0.862$ & $0.3539$ \\
case300 & 300 & 1 & $2.08$ & $2.362$ & $1.391$ & $0.5539$ \\*
 &  & 100 & ${0.4316}_{99/100}$ & ${0.705}_{99/100}$ & ${22.08}_{99/100}$ & ${11.18}_{99/100}$ \\
case1354pegase & 1,354 & 1 & $2.844$ & $3.044$ & $7.373$ & $2.985$ \\*
 &  & 100 & $0.05612$ & $0.1375$ & $5.781$ & $0.9891$ \\
GBnetwork & 2,224 & 1 & $2.912$ & $3.09$ & $10.9$ & $2.933$ \\*
 &  & 100 & $0.07442$ & $0.2106$ & $8.522$ & $1.448$ \\
case2848rte & 2,848 & 1 & $5.664$ & $6.703$ & $56.38$ & $6.117$ \\*
 &  & 100 & ${28.05}_{75/100}$ & ${4.131}_{75/100}$ & ${180.3}_{75/100}$ & ${19.86}_{75/100}$ \\
case2869pegase & 2,869 & 1 & $3.727$ & $3.647$ & $22.09$ & $7.409$ \\*
 &  & 100 & $0.1007$ & $0.3083$ & $13.59$ & $1.791$ \\
case3120sp & 3,120 & 1 & $4.692$ & $4.779$ & $36.91$ & $4.812$ \\*
 &  & 100 & $0.1594$ & $0.4183$ & $18.97$ & $2.174$ \\
case9241pegase & 9,241 & 1 & $7.888$ & $8.845$ & $114.9$ & $27.63$ \\*
 &  & 100 & $0.4634$ & $1.206$ & $74.68$ & $7.695$ \\
ACTIVSg25k & 25,000 & 1 & $8.028$ & $10.94$ & $194.1$ & $43.74$ \\*
 &  & 100 & $1.175$ & $2.755$ & $84.14$ & $12.73$ \\
ACTIVSg70k & 70,000 & 1 & $19.81$ & $29.96$ & $601.2$ & $167.8$ \\*
 &  & 100 & $5.012$ & $11.12$ & $287.9$ & $72.93$ \\
\end{longtable}
\endgroup

\begingroup
\small
\setlength{\tabcolsep}{3pt}
\renewcommand{\arraystretch}{1.06}
\begin{longtable}{@{}lrrrrr@{}}
\caption{Maximum normalised difference between the implicit directional derivative from each solver and the finite difference from pandapower on transmission networks. Where fewer than $2B$ checks were completed, subscripts give the count out of $2B$. The benchmarks used an NVIDIA RTX PRO 5000 Blackwell GPU and an AMD EPYC 7453 CPU.}\label{app:joint-transmission-accuracy}\\
\toprule
Case & $B$ & JAX native GPU & JAX native CPU & cuDSS GPU & KLU CPU \\
\midrule\endfirsthead
\multicolumn{6}{l}{\textit{Table~\ref{app:joint-transmission-accuracy} continued: transmission gradient error}}\\
\toprule
Case & $B$ & JAX native GPU & JAX native CPU & cuDSS GPU & KLU CPU \\
\midrule\endhead
\bottomrule\endfoot
case4gs & 1 & $1.75{\times}10^{-9}$ & $1.75{\times}10^{-9}$ & $1.75{\times}10^{-9}$ & $1.75{\times}10^{-9}$ \\*
 & 100 & $6.59{\times}10^{-9}$ & $6.59{\times}10^{-9}$ & $6.59{\times}10^{-9}$ & $6.59{\times}10^{-9}$ \\
case5 & 1 & $1.50{\times}10^{-8}$ & $1.50{\times}10^{-8}$ & $1.50{\times}10^{-8}$ & $1.50{\times}10^{-8}$ \\*
 & 100 & $1.81{\times}10^{-8}$ & $1.81{\times}10^{-8}$ & $1.81{\times}10^{-8}$ & $1.81{\times}10^{-8}$ \\
case6ww & 1 & $2.93{\times}10^{-8}$ & $2.93{\times}10^{-8}$ & $2.93{\times}10^{-8}$ & $2.93{\times}10^{-8}$ \\*
 & 100 & $2.96{\times}10^{-8}$ & $2.96{\times}10^{-8}$ & $2.96{\times}10^{-8}$ & $2.96{\times}10^{-8}$ \\
case9 & 1 & $2.71{\times}10^{-8}$ & $2.71{\times}10^{-8}$ & $2.71{\times}10^{-8}$ & $2.71{\times}10^{-8}$ \\*
 & 100 & $3.00{\times}10^{-8}$ & $3.00{\times}10^{-8}$ & $3.00{\times}10^{-8}$ & $3.00{\times}10^{-8}$ \\
create\_cigre\_network\_hv & 1 & $2.65{\times}10^{-8}$ & $2.65{\times}10^{-8}$ & $2.65{\times}10^{-8}$ & $2.65{\times}10^{-8}$ \\*
 & 100 & $2.73{\times}10^{-8}$ & $2.73{\times}10^{-8}$ & $2.73{\times}10^{-8}$ & $2.73{\times}10^{-8}$ \\
case14 & 1 & $3.31{\times}10^{-8}$ & $3.31{\times}10^{-8}$ & $3.31{\times}10^{-8}$ & $3.31{\times}10^{-8}$ \\*
 & 100 & $3.31{\times}10^{-8}$ & $3.31{\times}10^{-8}$ & $3.31{\times}10^{-8}$ & $3.31{\times}10^{-8}$ \\
case24\_ieee\_rts & 1 & $1.05{\times}10^{-8}$ & $1.05{\times}10^{-8}$ & $1.05{\times}10^{-8}$ & $1.05{\times}10^{-8}$ \\*
 & 100 & $1.14{\times}10^{-8}$ & $1.14{\times}10^{-8}$ & $1.14{\times}10^{-8}$ & $1.14{\times}10^{-8}$ \\
GBreducednetwork & 1 & $1.43{\times}10^{-8}$ & $1.43{\times}10^{-8}$ & $1.43{\times}10^{-8}$ & $1.43{\times}10^{-8}$ \\*
 & 100 & $1.51{\times}10^{-8}$ & $1.51{\times}10^{-8}$ & $1.51{\times}10^{-8}$ & $1.51{\times}10^{-8}$ \\
case30 & 1 & $3.41{\times}10^{-8}$ & $3.41{\times}10^{-8}$ & $3.41{\times}10^{-8}$ & $3.41{\times}10^{-8}$ \\*
 & 100 & $3.92{\times}10^{-8}$ & $3.92{\times}10^{-8}$ & $3.92{\times}10^{-8}$ & $3.92{\times}10^{-8}$ \\
case\_ieee30 & 1 & $2.58{\times}10^{-8}$ & $2.58{\times}10^{-8}$ & $2.58{\times}10^{-8}$ & $2.58{\times}10^{-8}$ \\*
 & 100 & $2.58{\times}10^{-8}$ & $2.58{\times}10^{-8}$ & $2.58{\times}10^{-8}$ & $2.58{\times}10^{-8}$ \\
case33bw & 1 & $1.71{\times}10^{-8}$ & $1.71{\times}10^{-8}$ & $1.71{\times}10^{-8}$ & $1.71{\times}10^{-8}$ \\*
 & 100 & $2.01{\times}10^{-5}$ & $2.01{\times}10^{-5}$ & $2.01{\times}10^{-5}$ & $2.01{\times}10^{-5}$ \\
case39 & 1 & $1.14{\times}10^{-8}$ & $1.14{\times}10^{-8}$ & $1.14{\times}10^{-8}$ & $1.14{\times}10^{-8}$ \\*
 & 100 & $1.20{\times}10^{-8}$ & $1.20{\times}10^{-8}$ & $1.20{\times}10^{-8}$ & $1.20{\times}10^{-8}$ \\
case57 & 1 & $2.87{\times}10^{-8}$ & $2.87{\times}10^{-8}$ & $2.87{\times}10^{-8}$ & $2.87{\times}10^{-8}$ \\*
 & 100 & $3.97{\times}10^{-7}$ & $3.97{\times}10^{-7}$ & $3.97{\times}10^{-7}$ & $3.97{\times}10^{-7}$ \\
case89pegase & 1 & $2.48{\times}10^{-8}$ & $2.48{\times}10^{-8}$ & $2.48{\times}10^{-8}$ & $2.48{\times}10^{-8}$ \\*
 & 100 & $2.53{\times}10^{-8}$ & $2.53{\times}10^{-8}$ & $2.53{\times}10^{-8}$ & $2.53{\times}10^{-8}$ \\
case118 & 1 & $7.75{\times}10^{-9}$ & $7.75{\times}10^{-9}$ & $7.75{\times}10^{-9}$ & $7.75{\times}10^{-9}$ \\*
 & 100 & $7.77{\times}10^{-9}$ & $7.77{\times}10^{-9}$ & $7.77{\times}10^{-9}$ & $7.77{\times}10^{-9}$ \\
case145 & 1 & -- & -- & -- & -- \\*
 & 100 & ${9.27{\times}10^{-7}}_{82/200}$ & ${9.27{\times}10^{-7}}_{82/200}$ & ${9.27{\times}10^{-7}}_{82/200}$ & -- \\
iceland & 1 & $2.89{\times}10^{-8}$ & $2.89{\times}10^{-8}$ & $2.89{\times}10^{-8}$ & $2.89{\times}10^{-8}$ \\*
 & 100 & $4.33{\times}10^{-7}$ & $4.33{\times}10^{-7}$ & $4.33{\times}10^{-7}$ & $4.33{\times}10^{-7}$ \\
case\_illinois200 & 1 & $2.06{\times}10^{-8}$ & $2.06{\times}10^{-8}$ & $2.06{\times}10^{-8}$ & $2.06{\times}10^{-8}$ \\*
 & 100 & $2.07{\times}10^{-8}$ & $2.07{\times}10^{-8}$ & $2.07{\times}10^{-8}$ & $2.07{\times}10^{-8}$ \\
case300 & 1 & $1.24{\times}10^{-7}$ & $1.24{\times}10^{-7}$ & $1.24{\times}10^{-7}$ & $1.24{\times}10^{-7}$ \\*
 & 100 & ${1.31{\times}10^{-7}}_{198/200}$ & ${1.31{\times}10^{-7}}_{198/200}$ & ${1.31{\times}10^{-7}}_{198/200}$ & ${1.31{\times}10^{-7}}_{198/200}$ \\
case1354pegase & 1 & $1.49{\times}10^{-8}$ & $1.49{\times}10^{-8}$ & $1.49{\times}10^{-8}$ & $1.49{\times}10^{-8}$ \\*
 & 100 & $1.50{\times}10^{-8}$ & $1.50{\times}10^{-8}$ & $1.50{\times}10^{-8}$ & $1.50{\times}10^{-8}$ \\
GBnetwork & 1 & $3.72{\times}10^{-8}$ & $3.72{\times}10^{-8}$ & $3.72{\times}10^{-8}$ & $3.72{\times}10^{-8}$ \\*
 & 100 & $3.74{\times}10^{-8}$ & $3.74{\times}10^{-8}$ & $3.74{\times}10^{-8}$ & $3.74{\times}10^{-8}$ \\
case2848rte & 1 & $1.05{\times}10^{-8}$ & $1.05{\times}10^{-8}$ & $1.05{\times}10^{-8}$ & $1.05{\times}10^{-8}$ \\*
 & 100 & ${1.44{\times}10^{-6}}_{150/200}$ & ${1.44{\times}10^{-6}}_{150/200}$ & ${1.44{\times}10^{-6}}_{150/200}$ & ${1.44{\times}10^{-6}}_{150/200}$ \\
case2869pegase & 1 & $2.64{\times}10^{-8}$ & $2.64{\times}10^{-8}$ & $2.64{\times}10^{-8}$ & $2.64{\times}10^{-8}$ \\*
 & 100 & $2.64{\times}10^{-8}$ & $2.64{\times}10^{-8}$ & $2.64{\times}10^{-8}$ & $2.64{\times}10^{-8}$ \\
case3120sp & 1 & $1.99{\times}10^{-8}$ & $1.99{\times}10^{-8}$ & $1.99{\times}10^{-8}$ & $1.99{\times}10^{-8}$ \\*
 & 100 & $2.03{\times}10^{-8}$ & $2.03{\times}10^{-8}$ & $2.03{\times}10^{-8}$ & $2.03{\times}10^{-8}$ \\
case9241pegase & 1 & $6.09{\times}10^{-8}$ & $6.09{\times}10^{-8}$ & $6.09{\times}10^{-8}$ & $6.09{\times}10^{-8}$ \\*
 & 100 & $6.31{\times}10^{-8}$ & $6.31{\times}10^{-8}$ & $6.31{\times}10^{-8}$ & $6.31{\times}10^{-8}$ \\
ACTIVSg25k & 1 & $5.42{\times}10^{-9}$ & $5.42{\times}10^{-9}$ & $5.42{\times}10^{-9}$ & $5.42{\times}10^{-9}$ \\*
 & 100 & $5.55{\times}10^{-9}$ & $5.55{\times}10^{-9}$ & $5.55{\times}10^{-9}$ & $5.55{\times}10^{-9}$ \\
ACTIVSg70k & 1 & ${4.56{\times}10^{-11}}_{1/2}$ & ${4.56{\times}10^{-11}}_{1/2}$ & ${4.56{\times}10^{-11}}_{1/2}$ & ${4.56{\times}10^{-11}}_{1/2}$ \\*
 & 100 & ${2.86{\times}10^{-7}}_{192/200}$ & ${2.86{\times}10^{-7}}_{192/200}$ & ${2.86{\times}10^{-7}}_{192/200}$ & ${2.86{\times}10^{-7}}_{192/200}$ \\
\end{longtable}
\endgroup

\twocolumn
\section{Additional figures}
\label{app:additional-figures}

\begin{figure}[!htbp]
  \centering
\includegraphics[width=\linewidth]{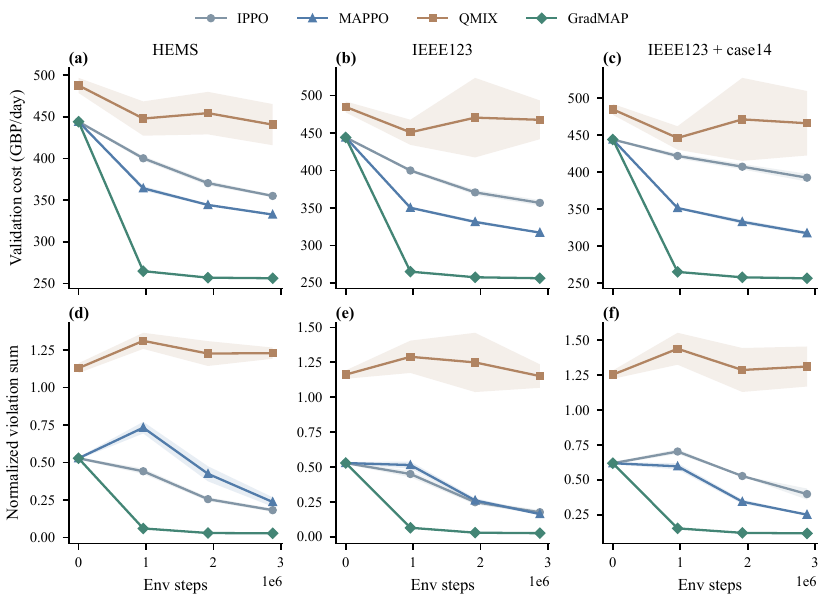}
  \caption{Validation cost and total normalised constraint violation at the same number of environment steps. Lines show the mean over three training seeds. Bands show one standard deviation. For QMIX, we discretise each device's power command into five equally spaced levels, while the other algorithms use continuous power commands.}
\label{fig:cs3-samples}
\end{figure}

\begin{figure}[!htbp]
  \centering
\includegraphics[width=\linewidth]{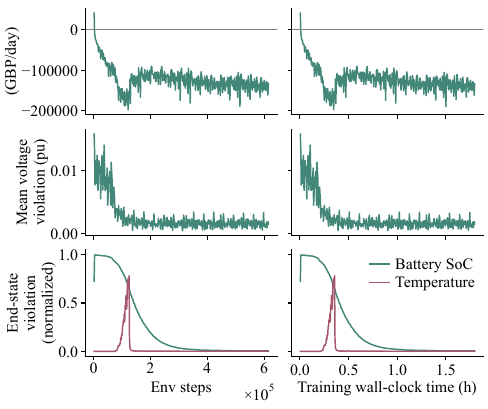}
  \caption{GradMAP training on the million-node network using four NVIDIA GH200 GPUs. Negative cost differences mean that GradMAP costs less than the naive policy on the same episodes. The middle row adds the largest node voltage shortfall below 0.9\,pu to the largest excess above 1.1\,pu, then averages over all time steps and environments. The right column shows cumulative update time (1.80\,h) and excludes compilation and warmup (3.02\,min combined).}
\label{fig:cs4-million-training}
\end{figure}

\begin{figure}[!htbp]
  \centering
\includegraphics[width=\linewidth]{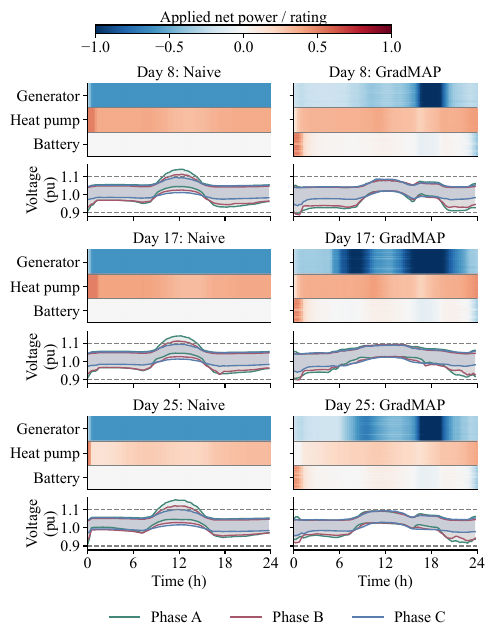}
  \caption{Dispatch of the naive and final GradMAP policies on test days 8, 17 and 25. The heatmaps show power as a fraction of rated power. Positive values indicate consumption or charging. Negative values indicate generation or discharge. The lower panels show the voltage range for each phase. Dashed lines mark the limits of 0.9 and 1.1\,pu, which is the targeted constraint level.}
\label{fig:cs4-million-dispatch}
\end{figure}

\end{document}